\documentclass{article}
\usepackage{iclr2026_conference,times}

\usepackage{amsmath,amsfonts,bm}

\def\eqref#1{equation~\ref{#1}}
\def\1{\bm{1}}

\DeclareMathAlphabet{\mathsfit}{\encodingdefault}{\sfdefault}{m}{sl}
\SetMathAlphabet{\mathsfit}{bold}{\encodingdefault}{\sfdefault}{bx}{n}

\usepackage{xcolor}
\usepackage{hyperref}
\usepackage{url}
\usepackage{marvosym}
\usepackage{xcolor}

\usepackage{multirow}

\usepackage{colortbl}

\usepackage{booktabs}

\usepackage{bm}

\usepackage{graphicx}

\usepackage{caption}

\usepackage{array}

\usepackage{amssymb}

\usepackage{amsmath}

\usepackage{cleveref}

\usepackage{wrapfig}

\usepackage{algorithm}
\usepackage{algorithmic}

\newcommand{\method}{NavCompose}

\definecolor{OpenSourceRow}{RGB}{238,246,255}
\definecolor{OpenSourceHeader}{RGB}{215,232,250}

\definecolor{SupervisedRow}{RGB}{246,242,255}
\definecolor{SupervisedHeader}{RGB}{228,219,247}

\definecolor{FoundationRow}{RGB}{255,248,235}
\definecolor{FoundationHeader}{RGB}{245,231,204}

\definecolor{PretrainRow}{RGB}{239,250,241}
\definecolor{PretrainHeader}{RGB}{216,238,220}

\definecolor{gtcolor}{RGB}{0,170,160}
\definecolor{predcolor}{RGB}{230,120,20}

\newcommand{\cattag}[2]{%
  \begingroup
  \setlength{\fboxsep}{1.2pt}%
  \raisebox{0pt}[0pt][0pt]{%
    \colorbox{#1}{\emph{#2}}%
  }%
  \endgroup
}

\title{Learning Composable Transition Representations for Visual Navigation}

\author{Changqing Zhou$^{1}$, Han Zhang$^{1}$, Shanzhi Gu$^{2}$, Zeyu Jiang$^{1}$, \\
\textbf{Yueru Luo$^{3}$, Zhipeng Luo$^{4}$, Changhao Chen$^{1, 5\textrm{\Letter}}$} \\
$^{1}$The Hong Kong University of Science and Technology (Guangzhou) \\
$^{2}$Hunan Huishiwei Intelligent Technology Co., Ltd \\
$^{3}$The Chinese University of Hong Kong, Shenzhen \\
$^{4}$Independent Researcher
$^{5}$The Hong Kong University of Science and Technology
}

\iclrfinalcopy
\begin{document}

\maketitle

\begingroup
\renewcommand{\thefootnote}{\textrm{\Letter}}
\footnotetext{Corresponding author.}
\endgroup

\begin{abstract}
What latent representation should an image-goal navigation policy use? Direct visual policies are efficient, but their representations are often learned primarily through action supervision and may fail to capture the transition structure underlying viewpoint changes. We propose \method, a self-supervised pre-training paradigm that learns structured navigation latents from unlabeled visual trajectories. \method~encodes relative visual transitions and explicitly regularizes them to be composable across consecutive observations and continuous along local trajectories. The learned representation is renderable and supports interpolation between observed viewpoints as well as short-horizon extrapolation beyond them, providing a compact model of local visual transitions. For downstream image-goal navigation, we freeze the pre-trained backbone and train only a lightweight waypoint prediction head. Across multiple navigation datasets, \method~achieves state-of-the-art waypoint prediction performance while maintaining strong accuracy with substantially fewer labeled trajectories. Its lightweight downstream architecture further enables fast inference, outperforming existing navigation models in runtime efficiency. Code will be released at \url{https://github.com/JuIvyy/NavCompose}.
\end{abstract}

\section{Introduction}
Image-goal navigation requires an embodied agent to reach a location specified by a target image using only egocentric visual observations, without access to the goal pose or a pre-built global map. The central challenge is {cross-view spatial reasoning}: given current and goal observations, the agent must infer how the viewpoint should change and translate this change into navigation decisions. This suggests that effective navigation representations should capture not only {what a scene looks like}, but also {how observations evolve across viewpoints}.

Most image-goal navigation methods learn visual representations jointly with navigation policies from trajectories annotated with actions or waypoints. ViNT~\citep{vint}, for example, directly maps context and goal images to waypoint predictions, while recent methods improve navigation through diffusion~\citep{cai2025navdp,zeng2025navidiffusor,nomad}, flow-based learning~\citep{gode2025flownav}, and geometry-aware planning~\citep{peng2025logoplanner,meng2025beings}. These approaches rely on navigation-specific trajectory supervision, which is substantially more expensive to collect than unlabeled visual sequences. This motivates a fundamental question:

\emph{Can navigation-relevant visual representations be pre-trained from unlabeled sequences and transferred to navigation tasks with limited labeled trajectories?}

Recent advances in self-supervised visual learning demonstrate the potential of large-scale unlabeled data for transferable representation learning. Methods such as DINO~\citep{dinov2,dinov3}, JEPA~\citep{jepa}, and RAE~\citep{raev2} learn powerful visual features without task-specific labels, while view-synthesis methods~\citep{rayzer,erayzer,xfactor} capture aspects of viewpoint variation. However, navigation requires more than representing individual observations or isolated pairwise changes. A useful representation of viewpoint evolution should satisfy two structural properties. First, \emph{compositionality}: consecutive local viewpoint changes should compose consistently to represent longer-range transformations. Second, \emph{continuity}: the representation should vary smoothly as the viewpoint evolves, enabling meaningful transitions between observed states and beyond them.

Existing transition-based representation learning provides important foundations but does not explicitly address these requirements for observation-driven navigation. XFactor~\citep{xfactor} learns relative-view representations through view reconstruction, but models individual transitions without imposing trajectory-level compositional structure. Latent action models such as ALAM~\citep{alam} and AC-LAM~\citep{aclam} investigate compositional latent dynamics, but primarily for manipulation policy learning. In contrast, we study \emph{observation-grounded visual transitions}, learning relative viewpoint changes directly from unlabeled visual trajectories without action or pose supervision.

\begin{figure}[t]
\centering
\includegraphics[width=0.95\textwidth]{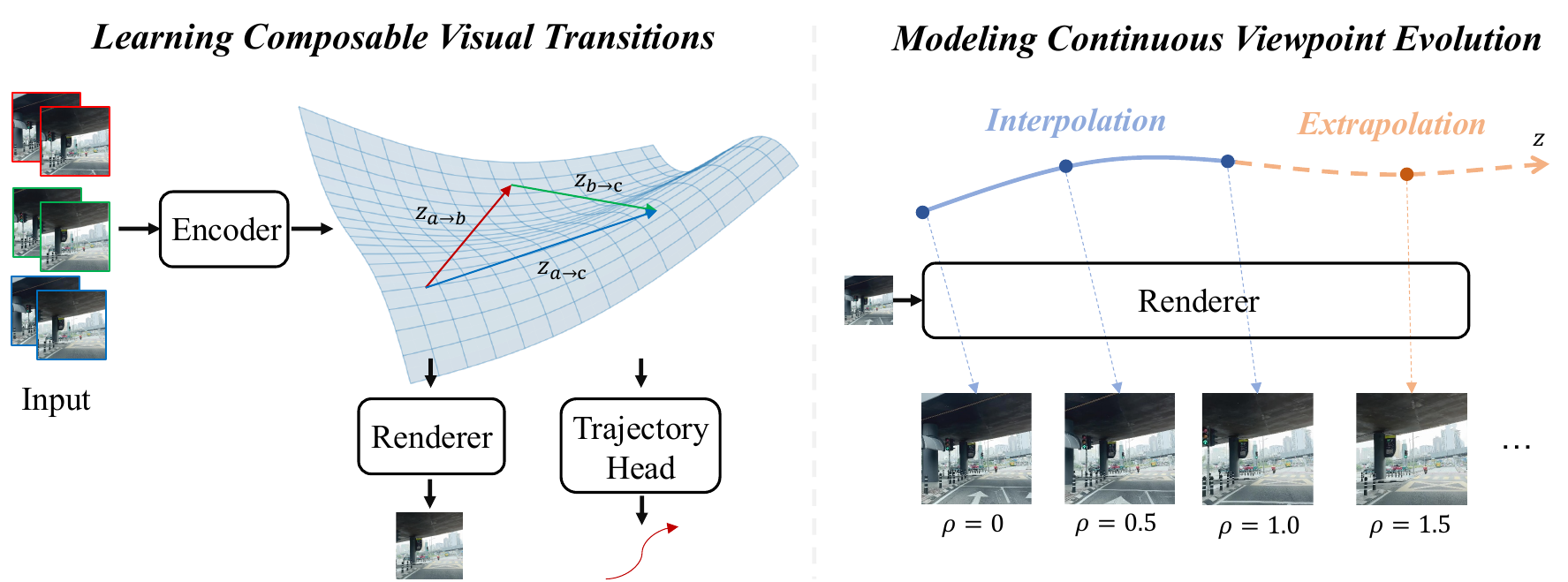}
\caption{ \textbf{Learning a structured latent space for visual transitions.} \method~learns relative viewpoint changes from unlabeled videos as \emph{composable and continuous} latent transitions. Consecutive transitions can be composed and decoded into future observations, while a lightweight trajectory head directly predicts navigation waypoints. The continuous latent structure further supports viewpoint interpolation (\(\rho \in [0,1]\)) and extrapolation (\(\rho > 1\)) beyond the observed trajectory.}
\vspace{-3mm}
\label{fig:teaser}
\end{figure}

To bridge this gap, we propose \method, a self-supervised framework that learns structured visual transition representations from unlabeled video. Given two observations, \method~encodes their relative viewpoint change into a latent transition, which is grounded through future-view reconstruction. This objective encourages the latent space to capture meaningful viewpoint transformations, where transitions compose consistently along trajectories rather than behaving as arbitrary latent codes. We further regularize the transition space to evolve smoothly over trajectories, allowing it to represent both observed and future viewpoint changes. After pre-training, we freeze the transition encoder and train only a lightweight waypoint head on labeled navigation trajectories, enabling large-scale unlabeled videos to provide transferable representations with limited navigation supervision.
The learned transition space provides a lightweight local visual transition model, where latent transitions can be composed and decoded to synthesize intermediate and short-horizon future observations. This capability relates to navigation world models~\citep{nwm,zhang2026rae,uninav}, but differs in purpose: view prediction serves as a self-supervised grounding signal for representation learning rather than an action-conditioned rollout mechanism. During navigation, \method~directly predicts waypoints from the learned transition representation without requiring visual generation.
Our contributions are summarized as follows:
\begin{itemize}
\item We formulate observation-grounded visual transition learning for image-goal navigation, shifting visual pre-training from representing individual observations to learning relative viewpoint transformations directly from unlabeled trajectories. 

\item We propose \method, a self-supervised framework that learns a composable and continuous latent transition space through view reconstruction, multi-step transition composition, and trajectory-level continuity regularization.

\item We demonstrate that the learned transition representation transfers effectively to image-goal navigation, achieving state-of-the-art waypoint prediction across multiple public benchmarks while substantially reducing the amount of navigation-specific trajectory supervision required. 
\end{itemize}

\section{Related Work}

\subsection{Image-Goal Conditioned Visual Navigation}

Image-goal conditioned visual navigation aims to learn policies that drive an agent from the current visual observation to a target image. Early generalist navigation policies, such as ViNT~\citep{vint}, formulate navigation as a goal-reaching problem and learn transferable visual-motor affordances from diverse robot trajectories. NoMaD~\citep{nomad} further introduces a goal-masked diffusion policy, unifying goal-directed navigation and goal-agnostic exploration within a single policy. More recent methods continue to improve the expressiveness and robustness of navigation policies through diffusion-based action generation, stronger visual perception, and planning-oriented policy designs, including NavDP~\citep{cai2025navdp}, NaviDiffuser~\citep{zeng2025navidiffusor}, FlowNav~\citep{gode2025flownav}, LoGoPlanner~\citep{peng2025logoplanner}, and BEINGS~\citep{meng2025beings}. 
These methods demonstrate strong progress in learning navigation behaviors from visual trajectories. However, their representations are often learned implicitly through action prediction or policy optimization. In contrast, our work explicitly studies the structure of the latent space itself and asks what kind of representation is more suitable for downstream navigation policy learning.

\subsection{Visual Representation Spaces for Navigation}

Another line of work investigates latent representation spaces for navigation world models and planning. Navigation World Models~\citep{nwm} learn action-conditioned visual dynamics by predicting future observations, showing that learned predictive models can support navigation planning in visual space. However, many world-model-based approaches rely on compressed VAE latents, which are efficient but may discard fine-grained spatial information that is important for precise navigation. Recent work therefore explores alternative representation spaces. For example, \citet{kim2026planning} studies compact VAE latent spaces for efficient planning, while ReL-NWM~\citep{zhang2025efficient} leverages a pre-trained DINOv3~\citep{dinov3} representation encoder and introduces mechanisms for integrating action signals and historical context. RAE-NWM~\citep{zhang2026rae} instead models navigation dynamics in a dense DINOv2~\citep{dinov2} representation space, motivated by the stronger structural and predictive properties of dense visual features. NavDreamer~\citep{huang2026navdreamer} further explores generative visual models as a navigation interface.
Beyond navigation-specific models, self-supervised representation learning methods such as DINOv2~\citep{dinov2} and JEPA~\citep{jepa} learn strong visual features without action labels, while geometry-oriented models~\citep{vggt,gpocc,legoocc,freeocc} expose 3D structure from image collections. Value-shaped latent models~\citep{destrade2025value} further suggest that representation geometry can be explicitly organized for planning. These works indicate that the geometry of the latent space is crucial for decision making. Our work follows this perspective but focuses on visual navigation: rather than using generic semantic or predictive features directly, we learn a pose-consistent latent space whose relative-motion embeddings are explicitly constrained to be compositionally additive.

\subsection{Learning from Unlabeled and Web-Scale Videos}

Large-scale data has become increasingly important for building generalizable navigation agents~\citep{kumar2020learning,ramrakhya2022habitat,kuno2026co,lin2026activemimic,dalal2025city}. Beyond robot-collected trajectories, recent works exploit web-scale human videos. UrbanNav~\citep{mei2026urbannav}, for example, constructs language-guided urban navigation data from web videos to train policies in diverse city environments. Our work is complementary to this direction: rather than increasing the diversity of navigation experience, we study how such visual trajectory data should be represented.
Unlabeled videos have also been used to learn latent transitions between frames. LAPO~\citep{lapo} and LAPA~\citep{lapa} infer latent actions with inverse and forward dynamics models, and use them as pseudo-action labels for policy pre-training in games and robotic manipulation. DynaMo~\citep{dynaMo} and Midway Network~\citep{midway} instead use latent dynamics as a pre-training objective for frame-level visual encoders, targeting visuomotor control and visual recognition, respectively. In these methods, the latent is constrained at most by an information bottleneck such as vector quantization, and is either imitated as a target or discarded after pre-training. ALAM~\citep{alam} and AC-LAM~\citep{aclam} further impose compositional structure on latent actions, but primarily for manipulation policy learning. In contrast, NavCompose explicitly structures the transition latent to compose across steps and scale with partial progress, grounds both properties through view rendering, and directly transfers this latent as the representation for image-goal navigation, a setting not addressed by these methods.

\section{Method}
\label{sec:method}

\begin{figure}[t]
\centering
\includegraphics[width=\textwidth]{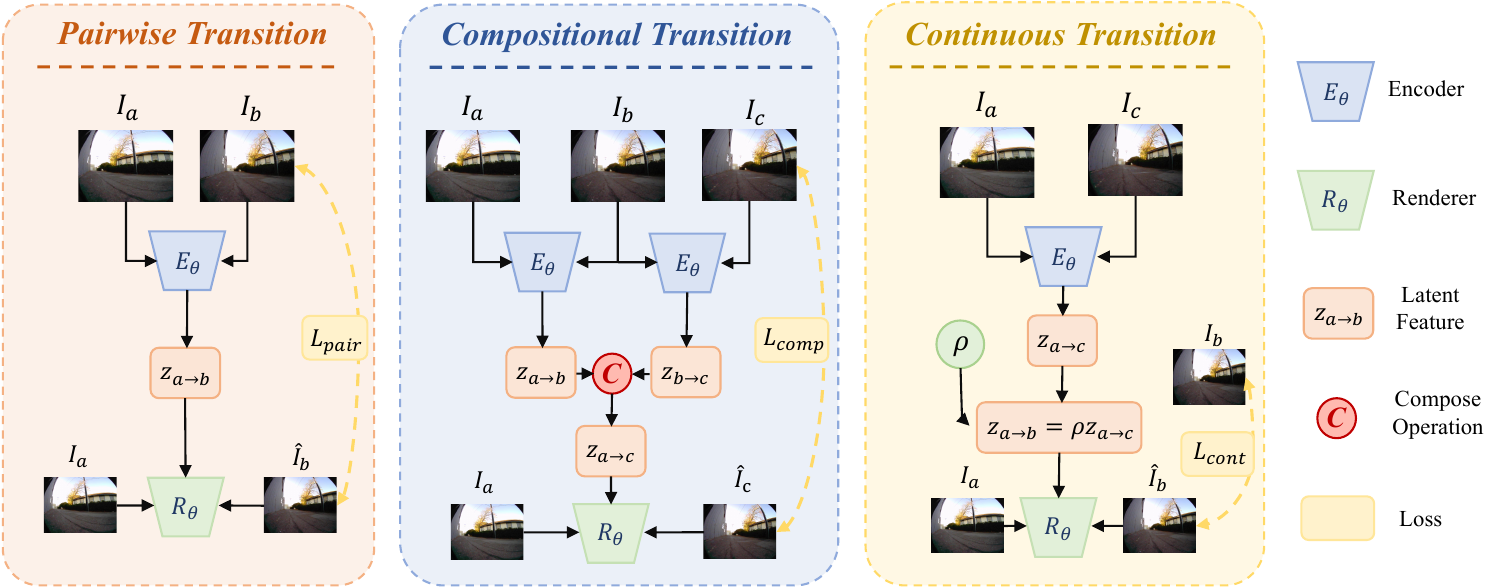}
\caption{
\textbf{Overview of NavCompose.}
We learn a structured visual transition space from unlabeled trajectories using three complementary objectives.
\emph{Pairwise transition grounding} learns renderable relative-viewpoint latents that capture the visual and geometric changes between observations.
\emph{Compositional transition structuring} encourages local transitions to accumulate consistently along trajectories, while \emph{continuous transition structuring} regularizes smooth latent evolution with viewpoint progress.
Together, these objectives establish a structured representation of viewpoint transformations, where transition latents encode trajectory-related motion patterns and can be effectively transferred to downstream waypoint prediction.
}
\label{fig:framework}
\end{figure}

\subsection{Overview}

\method~adopts a two-stage framework that decouples visual transition learning from navigation policy learning, as illustrated in~\Cref{fig:framework}.
\textit{In the first stage}, we pre-train a transition encoder $E_\theta$ and a source-conditioned renderer $R_\theta$ on large-scale unlabeled visual trajectories. Given two observations, the encoder maps them to a latent representation of their relative viewpoint change, while the renderer grounds this transition by reconstructing the target observation. We further impose \emph{compositionality} and \emph{continuity} constraints, encouraging transitions to accumulate consistently across multiple steps and vary smoothly with trajectory progress.
\textit{In the second stage}, we transfer the pre-trained representation to image-goal navigation using labeled navigation trajectories. We discard the renderer and freeze the pre-trained transition encoder. Given the current observation and a goal image, the frozen encoder produces a sequence of goal-relative transition latents, which are mapped to future waypoints by a lightweight trajectory head trained with labeled navigation trajectories. Thus, large-scale unlabeled videos provide the visual transition representation, while navigation supervision is required only for the final waypoint prediction module.

\subsection{Pairwise Transition Grounding}
We first learn a visual representation that explicitly captures the relative transformation between observations. Following the view-transfer formulation of XFactor~\citep{xfactor}, we represent the viewpoint change from a source observation to a target observation as a latent transition rather than encoding the two observations independently. This transition representation is learned through a transition encoder and a source-conditioned view renderer.

Given a source observation $I_a$ and a target observation $I_b$, the transition encoder predicts $z_{a\rightarrow b}=E_\theta(I_a,I_b)$, where $z_{a\rightarrow b}$ encodes the relative visual transition from $I_a$ to $I_b$. A renderer then reconstructs the target observation conditioned on the source image and the transition latent: $\hat I_b=R_\theta(I_a,z_{a\rightarrow b})$.
We optimize the reconstruction objective
\begin{equation}
\mathcal{L}_{\mathrm{pair}}
=
\|I_b-\hat I_b\|_1
+
\lambda_{\mathrm{lpips}}
\mathrm{LPIPS}(I_b,\hat I_b).
\end{equation}
where $\mathrm{LPIPS}$~\citep{zhang2018unreasonable} is a perceptual distance computed on deep network features.
This objective encourages the transition latent to capture viewpoint-related information that is sufficient for reconstructing the target observation. Building on this visually grounded representation, we further introduce geometric constraints to structure the latent space for visual navigation.

\subsection{Compositional Transition Structuring}

The pairwise view-prediction objective introduced above encourages the latent representation to encode the relative transformation between two observations. However, it does not explicitly constrain the geometry of the latent space. In particular, independently learned pairwise pose embeddings are not guaranteed to maintain consistent relationships across observations along a trajectory, nor do simple latent-space operations necessarily correspond to meaningful sequential motion. Such structure is especially important for visual navigation, where trajectories naturally arise from sequences of local viewpoint changes.

We therefore introduce a compositional constraint to encourage a structured transition space. Given three temporally ordered observations $(I_a,I_b,I_c)$, we first encode two consecutive transitions:
\begin{equation}
z_{a\rightarrow b}=E_\theta(I_a,I_b),
\qquad
z_{b\rightarrow c}=E_\theta(I_b,I_c).
\end{equation}
We then approximate the longer transition from $I_a$ to $I_c$ by adding the two local transitions together with a learned residual correction:
\begin{equation}
\tilde z_{a\rightarrow c}
=
z_{a\rightarrow b}
+
z_{b\rightarrow c}
+
sf_\phi\left(
[z_{a\rightarrow b};z_{b\rightarrow c}]
\right),
\end{equation}
where $f_\phi$ is a lightweight MLP and $s$ controls the magnitude of the residual term. The residual branch is initialized to zero, so the composition initially reduces to simple latent addition and gradually learns nonlinear corrections during training. Rather than directly enforcing $\tilde z_{a\rightarrow c}$ to match another latent vector, we supervise the composed transition through its visual consequence. Specifically, the composed latent is used with the initial observation to predict the final view:
\begin{equation}
\hat I_c = 
R_\theta(I_a,\tilde z_{a\rightarrow c}),
\end{equation}
with the objective
\begin{equation}
\mathcal{L}_{\mathrm{comp}} = 
\|I_c-\hat I_c\|_1
+
\lambda_{\mathrm{lpips}}
\mathrm{LPIPS}(I_c,\hat I_c).
\end{equation}

This objective encourages latent composition to reflect the accumulated viewpoint change along the trajectory, imposing a locally consistent structure on the transition space. Importantly, compositionality is grounded through future-view prediction rather than an abstract latent-space constraint, ensuring that the composed representation remains meaningful in observation space.

Compositional latent structure has also been explored in recent latent-action models such as ALAM~\citep{alam} and AC-LAM~\citep{aclam}, which organize action-like latents to support downstream manipulation policies. In contrast, we study compositionality as a representation-learning principle for image-goal navigation, where the learned transition latent encodes relative viewpoint changes and is directly transferred as a visual representation for waypoint prediction.

\subsection{Continuous Transition Structuring}

Geometric motion is inherently continuous: along a local trajectory, intermediate observations correspond to partial progress toward a farther viewpoint. We therefore encourage the transition latent to vary consistently with trajectory progress, such that changes in the latent representation correspond to continuous changes in viewpoint. We consider both interpolation between observed viewpoints and short-horizon extrapolation beyond them.

For interpolation, consider a source observation $I_a$, an endpoint observation $I_b$, and an intermediate observation $I_q$ sampled between them along the same local trajectory. We first encode the full transition
$
z_{a\rightarrow b}=E_\theta(I_a,I_b).
$
Let $\rho\in(0,1)$ denote the relative temporal progress of $I_q$ within the source--endpoint interval. We construct the intermediate transition by directly scaling the full displacement:
\begin{equation}
\tilde z_{a\rightarrow q}
=
\rho z_{a\rightarrow b}.
\end{equation}
The scaled latent is then decoded from the source observation:
\begin{equation}
\hat I_q
=
R_\theta(I_a,\tilde z_{a\rightarrow q}).
\end{equation}
This encourages proportional scaling of a transition latent to correspond to partial progress along the associated viewpoint change.

For extrapolation beyond the encoded transition, rather than directly scaling the latent by a factor larger than one, we extend the transition through repeated composition. Given a local displacement $z$, an integer number of steps is accumulated using the composition operation introduced above, while a fractional remainder is represented by a proportionally scaled displacement. For example, a $1.5\times$ transition is formed by composing $z$ with $0.5z$, whereas a $2\times$ transition is obtained by composing $z$ with itself. This allows short-horizon extrapolation to reuse the same compositional structure learned from consecutive viewpoint changes.

For both interpolation and extrapolation, the predicted query view is supervised by
\begin{equation}
\mathcal{L}_{\mathrm{cont}}
=
\|I_q-\hat I_q\|_1
+
\lambda_{\mathrm{lpips}}
\mathrm{LPIPS}(I_q,\hat I_q).
\end{equation}
Together, these objectives encourage the latent transition space to support both proportional progress within a local motion and consistent accumulation beyond it, introducing a continuous structure into the learned representation.

\subsection{Pre-Training Objective and Task Transfer}

The overall pre-training objective is defined as:
\begin{equation} \mathcal{L}_{\mathrm{pre}} = \mathcal{L}_{\mathrm{pair}} + \lambda_{\mathrm{comp}}\mathcal{L}_{\mathrm{comp}} + \lambda_{\mathrm{cont}}\mathcal{L}_{\mathrm{cont}}.
\end{equation}
After pre-training, we transfer the learned transition representation to image-goal navigation. We discard the renderer, freeze the transition encoder $E_\theta$, and train only a lightweight trajectory head $A_\phi$ using labeled navigation trajectories.
Given the current observation and a goal image, the frozen transition encoder extracts a sequence of goal-relative transition latents, which are fed into a lightweight trajectory head to predict future waypoints parameterized by $(\Delta x,\Delta y,\Delta\psi)$. Only the trajectory head is optimized with waypoint supervision, while the pre-trained transition encoder remains fixed.

\section{Experiments}

\subsection{Datasets}
We evaluate image-goal navigation on four real-world trajectory benchmarks: Go Stanford~\citep{gostanford}, RECON~\citep{recon}, SACSoN~\citep{sacson}, and SCAND~\citep{scand}. Each evaluation sample consists of a sequence of egocentric context observations, a goal image sampled from the same trajectory, and corresponding local waypoint annotations. For representation pre-training, we augment the navigation datasets with unlabeled videos from DL3DV~\citep{dl3dv}, ScanNet~\citep{scannet}, LAVN~\citep{lavn}, TartanGround~\citep{tartanground}, and CityWalker~\citep{citywalker}.
For all downstream benchmarks, representation pre-training uses only the training split, with no validation or test trajectories observed.

\subsection{Experimental Details}

As shown in~\Cref{tab:main_results}, we evaluate the transferability of unsupervised visual representations to downstream image-goal navigation. We first include existing \cattag{OpenSourceHeader}{navigation models} as task-specific reference methods for direct comparison on downstream navigation. We then compare two families of unsupervised pre-trained representations. \cattag{FoundationHeader}{Unsupervised foundation models} learn general-purpose visual features from large-scale unlabeled images or videos. \cattag{PretrainHeader}{Unsupervised geometry models}, in contrast, focus on learning geometric and viewpoint-dependent representations from unlabeled visual observations, typically through novel-view synthesis.

To isolate representation quality, we use the same frozen-backbone evaluation protocol for all representation-based methods. Each pre-trained visual backbone is frozen, and only a trajectory prediction head is trained with navigation supervision. This ensures that performance differences mainly reflect the quality of the learned representations. Representation pre-training uses no action, waypoint, pose, or other explicit geometric annotations; these labels are used only for downstream trajectory-head training. We evaluate trajectory prediction using Absolute Trajectory Error (ATE) and Relative Pose Error (RPE)~\citep{sturm2012evaluating}, where lower is better.

Our training consists of two stages.
For \textit{representation pre-training}, we train \method~on four NVIDIA RTX 4090 GPUs at a resolution of $256\times256$, using a 256-dimensional transition latent. The model is optimized for $150\mathrm{k}$ steps with AdamW~\citep{adamw}, using a learning rate of $4\times10^{-4}$, weight decay of $5\times10^{-3}$, and a per-GPU batch size of 32.
For \textit{trajectory-head training}, all pre-trained representation backbones are frozen, and only a lightweight trajectory prediction head is optimized with navigation supervision. The head is implemented as a 4-layer transformer decoder and is trained for $50\mathrm{k}$ steps using AdamW with a batch size of 256.

\begin{table*}[t]
\centering

\small
\caption{
Image-goal navigation results.
$^\dagger$We train XFactor using the same training data as \method.
Lower is better for ATE and RPE.
}
\label{tab:main_results}
\vspace{-1mm}
\resizebox{0.99\textwidth}{!}{
\begin{tabular}{l c c c c c c c c c c}
\toprule
\multirow{2}{*}{Method}
& \multicolumn{2}{c}{Go Stanford}
& \multicolumn{2}{c}{RECON}
& \multicolumn{2}{c}{SACSoN}
& \multicolumn{2}{c}{SCAND}
& \multicolumn{2}{c}{Average} \\
\cmidrule(lr){2-3} 
\cmidrule(lr){4-5}
\cmidrule(lr){6-7}
\cmidrule(lr){8-9}
\cmidrule(lr){10-11}
& ATE $\downarrow$ & RPE $\downarrow$
& ATE $\downarrow$ & RPE $\downarrow$
& ATE $\downarrow$ & RPE $\downarrow$
& ATE $\downarrow$ & RPE $\downarrow$
& ATE $\downarrow$ & RPE $\downarrow$ \\
\midrule

\rowcolor{OpenSourceHeader}
\multicolumn{11}{c}{\textit{Navigation Models}} \\

\rowcolor{OpenSourceRow}
ViNT~\citep{vint}
& 0.854 & 0.110
& 0.659 & 0.215
& 0.616 & 0.169
& 0.507 & 0.286
& 0.659 & 0.195 \\

\rowcolor{OpenSourceRow}
NoMaD~\citep{nomad}
& 1.158 & 0.133
& 1.220 & 0.262
& 1.274 & 0.286
& 1.025 & 0.345
& 1.169 & 0.257 \\

\rowcolor{OpenSourceRow}
NavDP~\citep{cai2025navdp}
& 0.840 & 0.242
& 0.952 & 0.259
& 0.738 & 0.439
& 0.649 & 0.413
& 0.795 & 0.338 \\

\rowcolor{OpenSourceRow}
FlowNav~\citep{gode2025flownav}
& 1.058 & 0.141
& 1.021 & 0.351
& 1.091 & 0.435
& 0.950 & 0.527
& 1.030 & 0.364 \\

\rowcolor{OpenSourceRow}
NWM~\citep{nwm}
& 0.895 & 0.120
& 0.326 & 0.115
& 0.497 & 0.258
& \textbf{0.463} & 0.231
& 0.545 & 0.181 \\

\midrule

\rowcolor{FoundationHeader}
\multicolumn{11}{c}{\textit{Unsupervised Foundation Models}} \\

\rowcolor{FoundationRow}
VAE~\citep{rombach2022high}
& 0.803 & 0.105
& 0.379 & 0.108
& 0.603 & 0.168
& 0.677 & 0.276
& 0.616 & 0.164 \\

\rowcolor{FoundationRow}
DINOv2~\citep{dinov2}
& 0.781 & 0.104
& 0.347 & 0.095
& 0.485 & 0.141
& 0.662 & 0.273
& 0.569 & 0.153 \\

\rowcolor{FoundationRow}
DINOv3~\citep{dinov3}
& 0.772 & 0.103
& 0.306 & 0.083
& 0.471 & 0.137
& 0.621 & 0.258
& 0.543 & 0.145 \\

\rowcolor{FoundationRow}
RAE~\citep{zheng2025diffusion}
& 0.771 & 0.102
& 0.299 & 0.091
& 0.459 & 0.136
& 0.603 & 0.251
& 0.533 & 0.145 \\

\rowcolor{FoundationRow}
RAEv2~\citep{raev2}
& \textbf{0.742} & 0.100
& 0.276 & 0.075
& 0.465 & 0.152
& 0.607 & 0.259
& 0.523 & 0.147 \\

\rowcolor{FoundationRow}
JEPA~\citep{jepa}
& 0.775 & 0.103
& 0.305 & 0.087
& 0.532 & 0.156
& 0.673 & 0.277
& 0.571 & 0.156 \\

\rowcolor{FoundationRow}
V-JEPA2~\citep{vjepa2}
& 0.793 & 0.103
& 0.322 & 0.094
& 0.573 & 0.163
& 0.612 & 0.281
& 0.575 & 0.160 \\

\midrule

\rowcolor{PretrainHeader}
\multicolumn{11}{c}{\textit{Unsupervised Geometry Models}} \\

\rowcolor{PretrainRow}
RayZer~\citep{rayzer}
& 0.783 & 0.104
& 0.327 & 0.094
& 0.616 & 0.172
& 0.645 & 0.281
& 0.593 & 0.163 \\

\rowcolor{PretrainRow}
ERayZer~\citep{erayzer}
& 0.769 & 0.101
& 0.253 & 0.070
& 0.462 & 0.138
& 0.587 & 0.253
& 0.518 & 0.141 \\

\rowcolor{PretrainRow}
NAS3R~\citep{nas3r}
& 0.773 & 0.102
& 0.302 & 0.083
& 0.524 & 0.148
& 0.649 & 0.258
& 0.562 & 0.148 \\

\rowcolor{PretrainRow}
XFactor$^\dagger$~\citep{xfactor}
& 0.782 & 0.103
& 0.289 & 0.078
& 0.586 & 0.166
& 0.641 & 0.263
& 0.575 & 0.153 \\

\rowcolor{PretrainRow}
\method
& 0.745 & \textbf{0.099}
& \textbf{0.250} & \textbf{0.067}
& \textbf{0.457} & \textbf{0.135}
& 0.543 & \textbf{0.229}
& \textbf{0.499} & \textbf{0.133} \\

\bottomrule
\end{tabular}
}
\end{table*}

\subsection{Main Results}

As shown in~\Cref{tab:main_results}, all pre-trained representations are frozen and evaluated with an identical training recipe, so their differences mainly reflect representation quality.
Within this group, \method~achieves the lowest average ATE and RPE, the best RPE on all four benchmarks, demonstrating that structured viewpoint transitions provide a strong and transferable representation for downstream navigation.
Compared with existing unsupervised geometry-based representations, \method~consistently improves navigation performance. For example, compared with ERayZer, \method~reduces the average ATE/RPE from $0.518/0.141$ to $0.499/0.133$, with improvements across individual benchmarks. \method~also outperforms XFactor, which uses the same visual data, enabling a direct comparison under matched pre-training conditions. These results indicate that explicitly modeling compositional and continuous viewpoint transitions enables visual-only pre-training to better capture navigation-relevant spatial dynamics.
Notably, \method~achieves competitive performance with task-specific navigation models while requiring only lightweight waypoint supervision after pre-training. Overall, these results demonstrate that large-scale unlabeled video pre-training with structured transition modeling can effectively bridge visual representation learning and downstream image-goal navigation.

\subsection{Ablation Studies}
\label{sec:ablation}

Unless otherwise stated, all ablations are conducted on RECON~\citep{recon} using the same training settings.  We first provide detailed ablations on the latent transition structure, composition function, and latent dimension.
We then analyze the effectiveness of our learned transition representation through navigation data-efficiency and model-profile studies.

\noindent\textbf{Ablation on latent transition structure.}
We first investigate how different structural constraints affect the learned transition representation. Starting from pairwise view reconstruction alone (i.e., XFactor~\citep{xfactor}), which obtains an ATE/RPE of 0.289/0.078, we progressively introduce compositional and continuous constraints. The compositional objective provides the largest individual improvement, reducing ATE/RPE to 0.264/0.071, indicating that explicitly modeling transition composition leads to a latent space that better captures navigation-relevant motion structure. The continuous objective alone yields a smaller improvement (0.273/0.073), but further reduces the error when combined with compositional learning, with the full model achieving the best performance of 0.250/0.067. This suggests that compositional and continuous constraints provide complementary structure for learning navigation-relevant transitions.

\noindent\textbf{Ablation on latent composition function.}
We further study how consecutive transitions are composed in the latent space. Direct latent addition assumes a strictly linear composition of motion and achieves an ATE/RPE of 0.283/0.080. To avoid imposing this linear assumption, we augment the additive composition with a learnable residual term that captures non-linear variations between transitions. This improves ATE/RPE to 0.250/0.067, suggesting that allowing non-linear transition dynamics better captures complex viewpoint changes and benefits downstream navigation.

\noindent\textbf{Ablation on latent dimension.}
We study the effect of the transition-latent dimension on downstream navigation. Performance improves consistently as the latent dimension increases, with ATE/RPE decreasing from 0.260/0.070 at 128 dimensions to 0.248/0.066 at 512 dimensions. This indicates that a larger latent space can encode richer viewpoint-transition information.

\noindent
\begin{minipage}[t]{0.36\linewidth}
\captionof{table}{Ablation of the pre-training objectives.}
\label{tab:ablation_objective}
\end{minipage}\hfill
\begin{minipage}[t]{0.29\linewidth}
\captionof{table}{Ablation of the composition operator.}
\label{tab:ablation_operator}
\end{minipage}\hfill
\begin{minipage}[t]{0.29\linewidth}
\captionof{table}{Ablation of the transition-latent dimension.}
\label{tab:ablation_dimension}
\end{minipage}
\noindent
\begin{minipage}[t]{0.36\linewidth}
\vspace{0pt}
\scriptsize\setlength{\tabcolsep}{3pt}
\begin{tabular*}{\linewidth}{@{\extracolsep{\fill}}lcccc@{}}
\toprule
Setting & $\mathcal{L}_{\mathrm{comp}}$ & $\mathcal{L}_{\mathrm{cont}}$ & ATE $\downarrow$ & RPE $\downarrow$ \\
\midrule
Pairwise only & --         & --         & 0.289 & 0.078 \\
Composable    & \checkmark & --         & 0.264 & 0.071 \\
Continuous    & --         & \checkmark & 0.273 & 0.073 \\
Full model    & \checkmark & \checkmark & 0.250 & 0.067 \\
\bottomrule
\end{tabular*}
\end{minipage}\hfill
\begin{minipage}[t]{0.29\linewidth}
\vspace{0pt}
\scriptsize\setlength{\tabcolsep}{3pt}
\begin{tabular*}{\linewidth}{@{\extracolsep{\fill}}lcc@{}}
\toprule
Operator & ATE $\downarrow$ & RPE $\downarrow$ \\
\midrule
$a+b$               & 0.283 & 0.080 \\
$a+b+sf_\phi([a,b])$ & 0.250 & 0.067 \\
\bottomrule
\end{tabular*}
\end{minipage}\hfill
\begin{minipage}[t]{0.29\linewidth}
\vspace{0pt}
\scriptsize\setlength{\tabcolsep}{3pt}
\begin{tabular*}{\linewidth}{@{\extracolsep{\fill}}ccc@{}}
\toprule
Latent dim. & ATE $\downarrow$ & RPE $\downarrow$ \\
\midrule
128 & 0.260 & 0.070 \\
256 & 0.250 & 0.067 \\
512 & 0.248 & 0.066 \\
\bottomrule
\end{tabular*}
\end{minipage}

\noindent\textbf{Navigation data efficiency.}
Finally, we examine how effectively the pre-trained representation transfers to navigation under limited waypoint supervision.
We freeze the pre-trained transition encoder and vary the fraction of labeled navigation trajectories used to train only the trajectory head.
As shown in~\Cref{tab:ablation_data_ratio}, NavCompose already achieves an ATE/RPE of $0.288/0.079$ using only $10\%$ of the navigation data, compared with $0.250/0.067$ when using the full training set.
Increasing the supervision to $30\%$ further reduces the error to $0.266/0.071$, while using $50\%$ of the data reaches $0.258/0.069$, approaching the performance obtained with full supervision.
The gradual improvement and early saturation indicate that the pre-trained representation captures navigation-relevant structure that can be efficiently adapted with substantially reduced task-specific supervision.
In contrast, ViNT, which is trained end-to-end, degrades sharply as labels are reduced (ATE rises from $0.659$ to $2.236$ at $10\%$).
Both frozen pre-trained representations remain robust, and \method~achieves the lowest ATE and RPE at every fraction, with a larger margin over E-RayZer when supervision is limited.
This suggests that the benefit of structured pre-training is more pronounced when labeled data is scarce.

\noindent\textbf{Model profile.}
We further compare \method~with existing navigation models in terms of both navigation accuracy and inference efficiency.
As shown in~\Cref{tab:model_profile}, \method~achieves the best performance on RECON, with an ATE/RPE of $0.250/0.067$, while requiring only $7.152$ ms per inference under standard eager execution, corresponding to $139.81$ FPS.
Compared with ViNT, \method~reduces ATE from $0.659$ to $0.250$ and RPE from $0.215$ to $0.067$, while running $1.61\times$ faster.
The efficiency advantage becomes even more pronounced compared with recent navigation models: \method~is over $6\times$ faster than NoMaD and FlowNav and over $10\times$ faster than NavDP.
Overall, \method~offers a favorable accuracy-efficiency trade-off, achieving strong navigation performance while maintaining efficient real-time inference.
This efficiency stems from the inference pipeline: \method~encodes only the current and goal images in a single forward pass, without the multi-frame context of ViNT or the iterative sampling of NoMaD and FlowNav.

\noindent
\begin{minipage}[t]{0.38\linewidth}
\captionof{table}{Navigation performance with different fractions of labeled data.}
\label{tab:ablation_data_ratio}
\end{minipage}\hfill
\begin{minipage}[t]{0.58\linewidth}
\captionof{table}{
\textbf{Model profile comparison.}
Inference latency and FPS are measured on a single NVIDIA RTX 4090 GPU, averaged over 500 inference runs.
}
\vspace{-15mm}
\label{tab:model_profile}
\end{minipage}
\noindent
\begin{minipage}[t]{0.38\linewidth}
\vspace{0pt}
\scriptsize\setlength{\tabcolsep}{3pt}
\begin{tabular*}{\linewidth}{@{\extracolsep{\fill}}cccc@{}}
\toprule
Training & \multicolumn{3}{c}{ATE/RPE $\downarrow$} \\
\cmidrule(l){2-4}
data & \method & ViNT & E-RayZer \\
\midrule
10\%  & 0.288/0.079 & 2.236/0.428 & 0.301/0.084 \\
30\%  & 0.266/0.071 & 1.305/0.366 & 0.281/0.077 \\
50\%  & 0.258/0.069 & 0.967/0.264 & 0.265/0.073 \\
100\% & 0.250/0.067 & 0.659/0.215 & 0.253/0.070 \\
\bottomrule
\end{tabular*}
\end{minipage}\hfill
\begin{minipage}[t]{0.58\linewidth}
\vspace{0pt}
\scriptsize\setlength{\tabcolsep}{3pt}
\begin{tabular*}{\linewidth}{@{\extracolsep{\fill}}lcccc@{}}
\toprule
Method & ATE $\downarrow$ & RPE $\downarrow$ & Latency (ms) $\downarrow$ & FPS $\uparrow$ \\
\midrule
ViNT        & 0.659 & 0.215 & 11.547 & 86.60 \\
NoMaD       & 1.220 & 0.262 & 43.212 & 23.14 \\
NavDP       & 0.952 & 0.259 & 82.238 & 12.16 \\
FlowNav     & 1.021 & 0.351 & 45.961 & 21.76 \\
\textbf{\method} & \textbf{0.250} & \textbf{0.067} & \textbf{7.152} & \textbf{139.81} \\
\bottomrule
\end{tabular*}
\end{minipage}

\subsection{Qualitative Results}
\label{sec:qualitative}
\begin{figure*}[h]
\centering
\includegraphics[width=\textwidth]{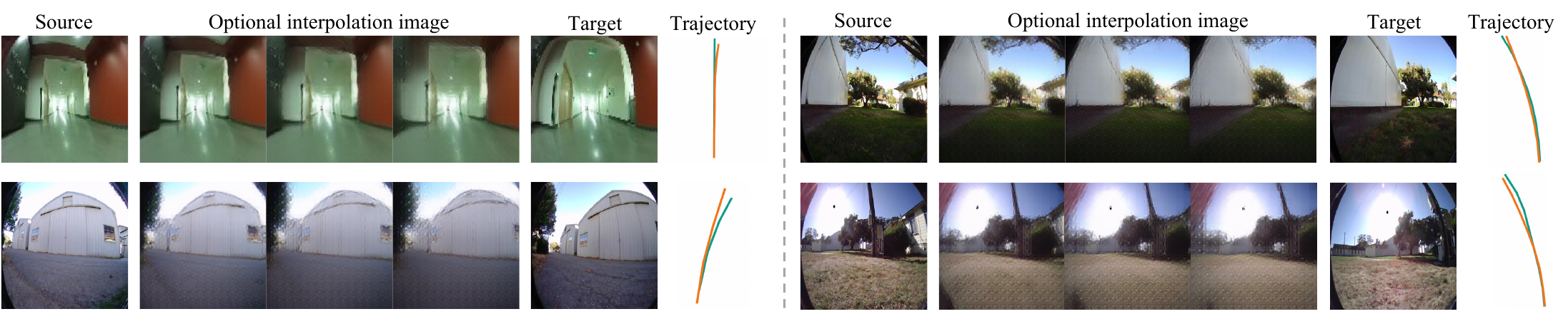}
\vspace{-3mm}
\caption{
\textbf{Qualitative results.} Each example contains a source image, several intermediate views rendered by interpolating in the learned latent transition space, and a target image. The right side shows the corresponding \textcolor{gtcolor}{ground-truth (GT)} trajectory and \textcolor{predcolor}{predicted (Pred)} trajectory.
}
\label{fig:qualitative_trajectory}
\end{figure*}
\noindent\textbf{Trajectory prediction.}
We further visualize trajectory prediction results in~\Cref{fig:qualitative_trajectory}. The interpolated views exhibit smooth visual transitions between the source and target observations, suggesting that the learned latent space captures continuous viewpoint changes. Moreover, the predicted trajectories remain close to the demonstrated paths across both indoor and outdoor scenes, indicating that the learned transition representations preserve navigation-relevant spatial structure.

\begin{figure*}[h]
\centering
\includegraphics[width=\textwidth]{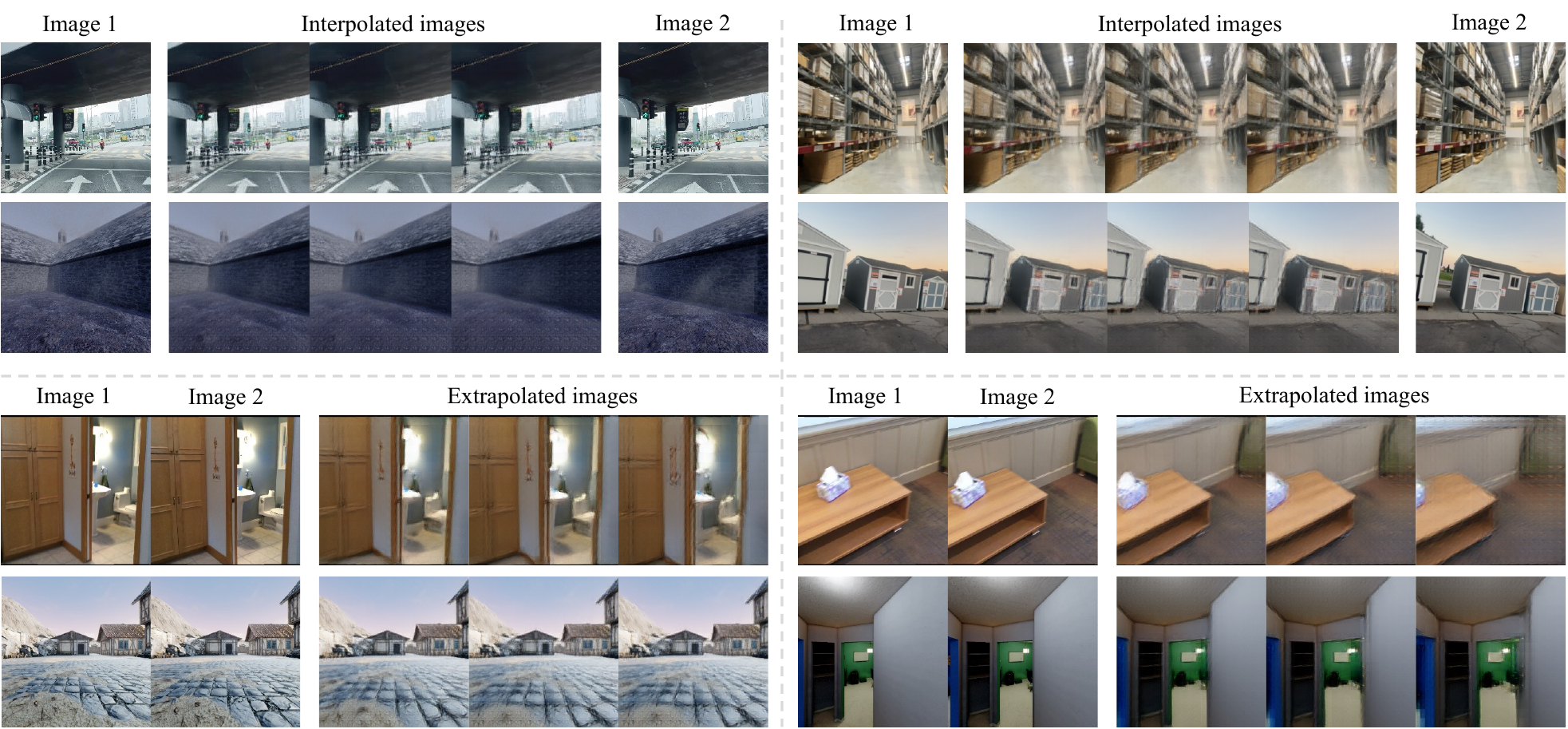}
\vspace{-2mm}
\caption{
\textbf{Latent interpolation and extrapolation.}
Top: given two observations, we interpolate the learned transition latent to render intermediate viewpoints.
Bottom: given two observations, we extrapolate the transition latent to predict future viewpoints beyond the observed pair.
Across diverse indoor and outdoor scenes, generated views evolve smoothly and coherently, indicating that the transition space captures continuous visual dynamics and serves as a lightweight world model.
}
\label{fig:inter_extra_mix}
\end{figure*}
\noindent\textbf{Latent interpolation and extrapolation.}
Beyond navigation trajectories, we further evaluate whether the learned transition latent captures general visual dynamics. As shown in~\Cref{fig:inter_extra_mix}, the model can generate plausible intermediate views through latent interpolation and predict future observations through extrapolation. These results demonstrate that the learned transition representation models coherent visual evolution between observations.

\subsection{Real-World Evaluation}
\label{sec:real_world}

\noindent\textbf{Experimental setup.}
To evaluate transfer to closed-loop physical navigation, we deploy \method~on a mobile robot.
We compare \method~with ViNT and NoMaD across six routes: Corridor, Garden, Pantry, Office, Bridge, and Canteen.
All methods use the same route-specific topological maps and downstream navigation and control stack.
We conduct ten trials per method on each route, yielding 60 trials per method and 180 trials in total.
A trial is successful if the robot reaches the predefined physical goal region and stops autonomously within it, without collision or human intervention.
Additional deployment details and qualitative visualizations are provided in the Appendix.

\begin{table}[h]
\centering
\footnotesize
\setlength{\tabcolsep}{4.5pt}
\caption{
\textbf{Real-world topological navigation results.}
Route-specific entries report successful trials out of ten.
The overall success rate (SR) is computed across 60 trials per method.
SD and SE (in percentage points) are the standard deviation and standard error of the six per-route success rates.
}
\label{tab:real_world_results}
\resizebox{0.8\linewidth}{!}{
\begin{tabular}{lcccccccccc}
\toprule
Method & Corridor & Garden & Pantry & Office & Bridge & Canteen & Overall SR & SD & SE \\
\midrule
ViNT    & 9/10 & 1/10 & 0/10 & 5/10 & 1/10 & 9/10 & 41.7\% & 41.2 & 16.8 \\
NoMaD   & 3/10 & 1/10 & 0/10 & 0/10 & 0/10 & 3/10 & 11.7\% & 14.7 & 6.0 \\
\method & 10/10 & 4/10 & 7/10 & 9/10 & 8/10 & 10/10 & 80.0\% & 22.8 & 9.3 \\
\bottomrule
\end{tabular}
}
\end{table}

\noindent\textbf{Results.}
As shown in~\Cref{tab:real_world_results}, \method~achieves the highest overall success rate of 80.0\% (48/60), compared with 41.7\% (25/60) for ViNT and 11.7\% (7/60) for NoMaD. \method~achieves the highest success rate on every route and completes all trials on Corridor and Canteen, with the largest gains on Pantry and Bridge.
We additionally report the standard deviation (SD) and standard error (SE) of the per-route success rates across the six routes.
These results demonstrate that \method~transfers effectively from offline training to closed-loop real-world navigation across diverse routes.

\section{Conclusion}
We presented \method, a self-supervised framework for learning structured visual transition representations from unlabeled videos for image-goal navigation. By grounding relative viewpoint changes through image reconstruction and modeling their compositional and continuous structure, \method~learns how observations evolve along trajectories. The resulting representation supports transition composition, viewpoint interpolation, and short-horizon extrapolation, while transferring effectively to navigation through a lightweight waypoint prediction head without visual rollout at inference. Experiments across multiple benchmarks demonstrate state-of-the-art waypoint prediction, label efficiency, and efficient inference. These results highlight the potential of unlabeled sequences for learning structured and transferable representations for embodied navigation.

\subsubsection*{Acknowledgments}

This work was supported by the National Natural Science Foundation of China (NSFC) under Grant Nos. 62388101 and 62573370, the Key Area Project of the Education Department of Guangdong Province (No. 2025ZDZX3051), and the “Yangcheng Scholar” Research Project of the Guangzhou Municipal Education Bureau (No. 2026316142).

\subsection*{AI Use Statement}

We used generative AI tools to assist with language polishing, LaTeX formatting, and system environment preparation, such as configuring experimental environments and assisting with deployment setup. The tools were not used to formulate research hypotheses, design the research methodology or experiments, or interpret the experimental results. All AI-assisted text and configurations were reviewed by the authors. We take full responsibility for the final content of this work, including all text, claims, and experimental artifacts produced with the aid of generative AI.

\bibliography{iclr2026_conference}

@inproceedings{nomad,
  title={Nomad: Goal masked diffusion policies for navigation and exploration},
  author={Sridhar, Ajay and Shah, Dhruv and Glossop, Catherine and Levine, Sergey},
  booktitle={2024 IEEE International Conference on Robotics and Automation (ICRA)},
  pages={63--70},
  year={2024},
  organization={IEEE}
}

@article{vint,
  title={ViNT: A foundation model for visual navigation},
  author={Shah, Dhruv and Sridhar, Ajay and Dashora, Nitish and Stachowicz, Kyle and Black, Kevin and Hirose, Noriaki and Levine, Sergey},
  journal={arXiv preprint arXiv:2306.14846},
  year={2023}
}

@article{kim2026planning,
  title={Planning in 8 Tokens: A Compact Discrete Tokenizer for Latent World Model},
  author={Kim, Dongwon and Seo, Gawon and Lee, Jinsung and Cho, Minsu and Kwak, Suha},
  journal={arXiv preprint arXiv:2603.05438},
  year={2026}
}

@article{zhang2026rae,
  title={RAE-NWM: Navigation World Model in Dense Visual Representation Space},
  author={Zhang, Mingkun and Shen, Wangtian and Zhang, Fan and Qin, Haijian and Pei, Zihao and Meng, Ziyang},
  journal={arXiv preprint arXiv:2603.09241},
  year={2026}
}

@article{cai2025navdp,
  title={Navdp: Learning sim-to-real navigation diffusion policy with privileged information guidance},
  author={Cai, Wenzhe and Peng, Jiaqi and Yang, Yuqiang and Zhang, Yujian and Wei, Meng and Wang, Hanqing and Chen, Yilun and Wang, Tai and Pang, Jiangmiao},
  journal={arXiv preprint arXiv:2505.08712},
  year={2025}
}

@inproceedings{nwm,
  title={Navigation world models},
  author={Bar, Amir and Zhou, Gaoyue and Tran, Danny and Darrell, Trevor and LeCun, Yann},
  booktitle={Proceedings of the Computer Vision and Pattern Recognition Conference},
  pages={15791--15801},
  year={2025}
}

@inproceedings{zeng2025navidiffusor,
  title={Navidiffusor: Cost-guided diffusion model for visual navigation},
  author={Zeng, Yiming and Ren, Hao and Wang, Shuhang and Huang, Junlong and Cheng, Hui},
  booktitle={2025 IEEE International Conference on Robotics and Automation (ICRA)},
  pages={11994--12001},
  year={2025},
  organization={IEEE}
}

@inproceedings{gode2025flownav,
  title={Flownav: Combining flow matching and depth priors for efficient navigation},
  author={Gode, Samiran and Nayak, Abhijeet and Oliveira, D{\'e}bora NP and Krawez, Michael and Schmid, Cordelia and Burgard, Wolfram},
  booktitle={2025 IEEE/RSJ International Conference on Intelligent Robots and Systems (IROS)},
  pages={17762--17768},
  year={2025},
  organization={IEEE}
}

@article{peng2025logoplanner,
  title={Logoplanner: Localization grounded navigation policy with metric-aware visual geometry},
  author={Peng, Jiaqi and Cai, Wenzhe and Yang, Yuqiang and Wang, Tai and Shen, Yuan and Pang, Jiangmiao},
  journal={arXiv preprint arXiv:2512.19629},
  year={2025}
}

@inproceedings{meng2025beings,
  title={Beings: Bayesian embodied image-goal navigation with gaussian splatting},
  author={Meng, Wugang and Wu, Tianfu and Yin, Huan and Zhang, Fumin},
  booktitle={2025 IEEE International Conference on Robotics and Automation (ICRA)},
  pages={5252--5258},
  year={2025},
  organization={IEEE}
}

@article{huang2026navdreamer,
  title={NavDreamer: Video Models as Zero-Shot 3D Navigators},
  author={Huang, Xijie and Gai, Weiqi and Wu, Tianyue and Wang, Congyu and Liu, Zhiyang and Zhou, Xin and Wu, Yuze and Gao, Fei},
  journal={arXiv preprint arXiv:2602.09765},
  year={2026}
}

@inproceedings{mei2026urbannav,
  title={UrbanNav: Learning Language-Guided Embodied Urban Navigation from Web-Scale Human Trajectories},
  author={Mei, Yanghong and Yang, Yirong and Guo, Longteng and Wang, Qunbo and Yu, Ming-Ming and He, Xingjian and Wu, Wenjun and Liu, Jing},
  booktitle={Proceedings of the AAAI Conference on Artificial Intelligence},
  volume={40},
  number={22},
  pages={18505--18513},
  year={2026}
}

@article{destrade2025value,
  title={Value-guided action planning with JEPA world models},
  author={Destrade, Matthieu and Bounou, Oumayma and Lidec, Quentin Le and Ponce, Jean and LeCun, Yann},
  journal={arXiv preprint arXiv:2601.00844},
  year={2025}
}

@article{zhang2025efficient,
  title={Efficient Image-Goal Navigation with Representative Latent World Model},
  author={Zhang, Zhiwei and Zhang, Hui and Huang, Kaihong and Shi, Chenghao and Lu, Huimin},
  journal={arXiv preprint arXiv:2511.11011},
  year={2025}
}

@inproceedings{vggt,
  title={Vggt: Visual geometry grounded transformer},
  author={Wang, Jianyuan and Chen, Minghao and Karaev, Nikita and Vedaldi, Andrea and Rupprecht, Christian and Novotny, David},
  booktitle={Proceedings of the Computer Vision and Pattern Recognition Conference},
  pages={5294--5306},
  year={2025}
}

@article{dinov2,
  title={Dinov2: Learning robust visual features without supervision},
  author={Oquab, Maxime and Darcet, Timoth{\'e}e and Moutakanni, Th{\'e}o and Vo, Huy and Szafraniec, Marc and Khalidov, Vasil and Fernandez, Pierre and Haziza, Daniel and Massa, Francisco and El-Nouby, Alaaeldin and others},
  journal={arXiv preprint arXiv:2304.07193},
  year={2023}
}

@article{dinov3,
  title={Dinov3},
  author={Sim{\'e}oni, Oriane and Vo, Huy V and Seitzer, Maximilian and Baldassarre, Federico and Oquab, Maxime and Jose, Cijo and Khalidov, Vasil and Szafraniec, Marc and Yi, Seungeun and Ramamonjisoa, Micha{\"e}l and others},
  journal={arXiv preprint arXiv:2508.10104},
  year={2025}
}

@inproceedings{rombach2022high,
  title={High-resolution image synthesis with latent diffusion models},
  author={Rombach, Robin and Blattmann, Andreas and Lorenz, Dominik and Esser, Patrick and Ommer, Bj{\"o}rn},
  booktitle={Proceedings of the IEEE/CVF conference on computer vision and pattern recognition},
  pages={10684--10695},
  year={2022}
}

@article{recon,
  title={Rapid exploration for open-world navigation with latent goal models},
  author={Shah, Dhruv and Eysenbach, Benjamin and Kahn, Gregory and Rhinehart, Nicholas and Levine, Sergey},
  journal={arXiv preprint arXiv:2104.05859},
  year={2021}
}

@article{sacson,
  title={Sacson: Scalable autonomous control for social navigation},
  author={Hirose, Noriaki and Shah, Dhruv and Sridhar, Ajay and Levine, Sergey},
  journal={IEEE Robotics and Automation Letters},
  volume={9},
  number={1},
  pages={49--56},
  year={2023},
  publisher={IEEE}
}

@article{gostanford,
  title={Deep visual mpc-policy learning for navigation},
  author={Hirose, Noriaki and Xia, Fei and Mart{\'\i}n-Mart{\'\i}n, Roberto and Sadeghian, Amir and Savarese, Silvio},
  journal={IEEE Robotics and Automation Letters},
  volume={4},
  number={4},
  pages={3184--3191},
  year={2019},
  publisher={IEEE}
}

@article{scand,
  title={Socially compliant navigation dataset (scand): A large-scale dataset of demonstrations for social navigation},
  author={Karnan, Haresh and Nair, Anirudh and Xiao, Xuesu and Warnell, Garrett and Pirk, S{\"o}ren and Toshev, Alexander and Hart, Justin and Biswas, Joydeep and Stone, Peter},
  journal={IEEE Robotics and Automation Letters},
  volume={7},
  number={4},
  pages={11807--11814},
  year={2022},
  publisher={IEEE}
}

@inproceedings{scannet,
  title={Scannet: Richly-annotated 3d reconstructions of indoor scenes},
  author={Dai, Angela and Chang, Angel X and Savva, Manolis and Halber, Maciej and Funkhouser, Thomas and Nie{\ss}ner, Matthias},
  booktitle={Proceedings of the IEEE conference on computer vision and pattern recognition},
  pages={5828--5839},
  year={2017}
}

@inproceedings{dl3dv,
  title={Dl3dv-10k: A large-scale scene dataset for deep learning-based 3d vision},
  author={Ling, Lu and Sheng, Yichen and Tu, Zhi and Zhao, Wentian and Xin, Cheng and Wan, Kun and Yu, Lantao and Guo, Qianyu and Yu, Zixun and Lu, Yawen and others},
  booktitle={Proceedings of the IEEE/CVF Conference on Computer Vision and Pattern Recognition},
  pages={22160--22169},
  year={2024}
}

@inproceedings{citywalker,
  title={Citywalker: Learning embodied urban navigation from web-scale videos},
  author={Liu, Xinhao and Li, Jintong and Jiang, Yicheng and Sujay, Niranjan and Yang, Zhicheng and Zhang, Juexiao and Abanes, John and Zhang, Jing and Feng, Chen},
  booktitle={Proceedings of the Computer Vision and Pattern Recognition Conference},
  pages={6875--6885},
  year={2025}
}

@article{lavn,
  title={A landmark-aware visual navigation dataset},
  author={Johnson, Faith and Cao, Bryan Bo and Dana, Kristin and Jain, Shubham and Ashok, Ashwin},
  journal={arXiv preprint arXiv:2402.14281},
  year={2024}
}

@inproceedings{tartanground,
  title={Tartanground: A large-scale dataset for ground robot perception and navigation},
  author={Patel, Manthan and Yang, Fan and Qiu, Yuheng and Cadena, Cesar and Scherer, Sebastian and Hutter, Marco and Wang, Wenshan},
  booktitle={2025 IEEE/RSJ International Conference on Intelligent Robots and Systems (IROS)},
  pages={20524--20531},
  year={2025},
  organization={IEEE}
}

@article{zheng2025diffusion,
  title={Diffusion transformers with representation autoencoders},
  author={Zheng, Boyang and Ma, Nanye and Tong, Shengbang and Xie, Saining},
  journal={arXiv preprint arXiv:2510.11690},
  year={2025}
}

@article{aclam,
  title={Learning Additively Compositional Latent Actions for Embodied AI},
  author={Wei, Hangxing and Chen, Xiaoyu and Zhang, Chuheng and Pearce, Tim and Chen, Jianyu and Lamb, Alex and Zhao, Li and Bian, Jiang},
  journal={arXiv preprint arXiv:2604.03340},
  year={2026}
}

@article{alam,
  title={ALAM: Algebraically Consistent Latent Transitions for Vision-Language-Action Models},
  author={Tang, Zuojin and Liu, Haoyun and Chang, Xinyuan and Wu, Changjie and Huo, Dongjie and Yang, Yandan and Liu, Bin and Cai, Zhejia and Xiong, Feng and Xu, Mu and others},
  journal={arXiv preprint arXiv:2605.10819},
  year={2026}
}

@article{xfactor,
  title={True self-supervised novel view synthesis is transferable},
  author={Mitchel, Thomas W and Ryu, Hyunwoo and Sitzmann, Vincent},
  journal={arXiv preprint arXiv:2510.13063},
  year={2025}
}

@inproceedings{jepa,
  title={Self-supervised learning from images with a joint-embedding predictive architecture},
  author={Assran, Mahmoud and Duval, Quentin and Misra, Ishan and Bojanowski, Piotr and Vincent, Pascal and Rabbat, Michael and LeCun, Yann and Ballas, Nicolas},
  booktitle={Proceedings of the IEEE/CVF conference on computer vision and pattern recognition},
  pages={15619--15629},
  year={2023}
}

@article{vjepa2,
  title={V-jepa 2: Self-supervised video models enable understanding, prediction and planning},
  author={Assran, Mido and Bardes, Adrien and Fan, David and Garrido, Quentin and Howes, Russell and Muckley, Matthew and Rizvi, Ammar and Roberts, Claire and Sinha, Koustuv and Zholus, Artem and others},
  journal={arXiv preprint arXiv:2506.09985},
  year={2025}
}

@inproceedings{kumar2020learning,
  title={Learning navigation subroutines from egocentric videos},
  author={Kumar, Ashish and Gupta, Saurabh and Malik, Jitendra},
  booktitle={Conference on Robot Learning},
  pages={617--626},
  year={2020},
  organization={PMLR}
}

@inproceedings{ramrakhya2022habitat,
  title={Habitat-web: Learning embodied object-search strategies from human demonstrations at scale},
  author={Ramrakhya, Ram and Undersander, Eric and Batra, Dhruv and Das, Abhishek},
  booktitle={Proceedings of the IEEE/CVF conference on computer vision and pattern recognition},
  pages={5173--5183},
  year={2022}
}

@article{kuno2026co,
  title={Co-training with Ego-centric Video and Demonstration for Robot Navigation Task},
  author={Kuno, Shoya and Ouchi, Yumo and Suzuki, Kanata},
  journal={arXiv preprint arXiv:2606.01951},
  year={2026}
}

@article{lin2026activemimic,
  title={ActiveMimic: Egocentric Video Pretraining with Active Perception},
  author={Lin, Xingyao and Zhong, Guojin and Lu, Tianyi and Ye, Ziyi and Zhu, Yichen and Wu, Zuxuan and Jiang, Yu-Gang},
  journal={arXiv preprint arXiv:2606.06194},
  year={2026}
}

@article{dalal2025city,
  title={City Navigation in the Wild: Exploring Emergent Navigation from Web-Scale Knowledge in MLLMs},
  author={Dalal, Dwip and Mishra, Utkarsh and Ahuja, Narendra and Jojic, Nebojsa},
  journal={arXiv preprint arXiv:2512.15933},
  year={2025}
}

@article{raev2,
  title={Improved Baselines with Representation Autoencoders},
  author={Singh, Jaskirat and Zheng, Boyang and Wu, Zongze and Zhang, Richard and Shechtman, Eli and Xie, Saining},
  journal={arXiv preprint arXiv:2605.18324},
  year={2026}
}

@inproceedings{sturm2012evaluating,
  title={Evaluating egomotion and structure-from-motion approaches using the TUM RGB-D benchmark},
  author={Sturm, J{\"u}rgen and Burgard, Wolfram and Cremers, Daniel},
  booktitle={Proc. of the Workshop on Color-Depth Camera Fusion in Robotics at the IEEE/RJS International Conference on Intelligent Robot Systems (IROS)},
  volume={13},
  pages={6},
  year={2012}
}

@article{adamw,
  title={Decoupled weight decay regularization},
  author={Loshchilov, Ilya and Hutter, Frank},
  journal={arXiv preprint arXiv:1711.05101},
  year={2017}
}

@inproceedings{lpips,
  title={The unreasonable effectiveness of deep features as a perceptual metric},
  author={Zhang, Richard and Isola, Phillip and Efros, Alexei A and Shechtman, Eli and Wang, Oliver},
  booktitle={Proceedings of the IEEE conference on computer vision and pattern recognition},
  pages={586--595},
  year={2018}
}

@inproceedings{rayzer,
  title={Rayzer: A self-supervised large view synthesis model},
  author={Jiang, Hanwen and Tan, Hao and Wang, Peng and Jin, Haian and Zhao, Yue and Bi, Sai and Zhang, Kai and Luan, Fujun and Sunkavalli, Kalyan and Huang, Qixing and others},
  booktitle={Proceedings of the IEEE/CVF International Conference on Computer Vision},
  pages={4918--4929},
  year={2025}
}

@inproceedings{erayzer,
  title={E-rayzer: Self-supervised 3d reconstruction as spatial visual pre-training},
  author={Zhao, Qitao and Tan, Hao and Wang, Qianqian and Bi, Sai and Zhang, Kai and Sunkavalli, Kalyan and Tulsiani, Shubham and Jiang, Hanwen},
  booktitle={Proceedings of the IEEE/CVF Conference on Computer Vision and Pattern Recognition},
  pages={7525--7535},
  year={2026}
}

@inproceedings{nas3r,
  title={From None to All: Self-Supervised 3D Reconstruction via Novel View Synthesis},
  author={Huang, Ranran and Luo, Weixun and Mao, Ye and Mikolajczyk, Krystian},
  booktitle={Proceedings of the IEEE/CVF Conference on Computer Vision and Pattern Recognition},
  pages={37358--37369},
  year={2026}
}

@misc{uninav,
      title={UniNav: A Unified World-Action Diffusion Model for Visual Navigation}, 
      author={Changqing Zhou and Yueru Luo and Zeyu Jiang and Changhao Chen},
      year={2026},
      eprint={2608.03244},
      archivePrefix={arXiv},
      primaryClass={cs.AI},
      url={https://arxiv.org/abs/2608.03244}, 
}

@inproceedings{lapo,
  title={Learning to act without actions},
  author={Schmidt, Dominik and Jiang, Minqi},
  booktitle={International Conference on Learning Representations},
  volume={2024},
  pages={9379--9395},
  year={2024}
}

@inproceedings{lapa,
  title={Latent action pretraining from videos},
  author={Ye, Seonghyeon and Jang, Joel and Jeon, Byeongguk and Joo, Se June and Yang, Jianwei and Peng, Baolin and Mandlekar, Ajay and Tan, Reuben and Chao, Yu-Wei and Lin, Bill Yuchen and others},
  booktitle={International Conference on Learning Representations},
  volume={2025},
  pages={28213--28239},
  year={2025}
}

@article{dynaMo,
  title={Dynamo: In-domain dynamics pretraining for visuo-motor control},
  author={Cui, Zichen J and Pan, Hengkai and Iyer, Aadhithya and Haldar, Siddhant and Pinto, Lerrel},
  journal={Advances in Neural Information Processing Systems},
  volume={37},
  pages={33933--33961},
  year={2024}
}

@inproceedings{midway,
  title={Midway network: Learning representations for recognition and motion from latent dynamics},
  author={Hoang, Christopher and Ren, Mengye},
  booktitle={International Conference on Learning Representations},
  volume={2026},
  pages={86513--86534},
  year={2026}
}

@inproceedings{zhang2018unreasonable,
  title={The unreasonable effectiveness of deep features as a perceptual metric},
  author={Zhang, Richard and Isola, Phillip and Efros, Alexei A and Shechtman, Eli and Wang, Oliver},
  booktitle={2018 IEEE/CVF conference on computer vision and pattern recognition},
  pages={586--595},
  year={2018},
  organization={IEEE}
}

@inproceedings{gpocc,
  title={Generalizing Visual Geometry Priors to Sparse Gaussian Occupancy Prediction},
  author={Zhou, Changqing and Luo, Yueru and Chen, Changhao},
  booktitle={Proceedings of the IEEE/CVF Conference on Computer Vision and Pattern Recognition},
  pages={28578--28587},
  year={2026}
}

@inproceedings{legoocc,
  title={Monocular open vocabulary occupancy prediction for indoor scenes},
  author={Zhou, Changqing and Luo, Yueru and Zhang, Han and Jiang, Zeyu and Chen, Changhao},
  booktitle={Proceedings of the IEEE/CVF Conference on Computer Vision and Pattern Recognition},
  pages={21627--21637},
  year={2026}
}

@inproceedings{freeocc,
  title     = {FreeOcc: Training-Free Embodied Open-Vocabulary Occupancy Prediction},
  author    = {Jiang, Zeyu and Zhou, Changqing and Zuo, Xingxing and Chen, Changhao},
  booktitle = {Robotics: Science and Systems (RSS)},
  year      = {2026}
}
\bibliographystyle{iclr2026_conference}

\newpage
\appendix

\section{Appendix}

\subsection{Geometric Consistency of the Transition Latent}
\label{sec:geo_consistency}

If the transition latent $z_{a\to b}=E_\theta(I_a,I_b)$ encodes relative camera motion rather than scene content,
it should satisfy three properties, none of which is used as a training objective:
(i) \emph{cross-scene transfer}: the same motion produces the same view change in any scene;
(ii) \emph{inverse consistency}: moving back undoes moving forward;
(iii) \emph{cycle consistency}: a closed loop of motions returns to the start.

\noindent\textbf{Setup.}
We evaluate the frozen encoder $E_\theta$ and renderer $R_\theta$ on held-out scenes with ground-truth poses
from RECON (659 outdoor sessions) and ScanNet (67 indoor rooms).
Each test renders a source image with a given latent and compares the result with a reference image.
For \emph{transfer}, we take $z_{a_0\to a_1}$ from one scene and a pair $(I_{b_0}, I_{b_1})$ from another scene
with the near-same ground-truth relative pose (within $0.1$\,m and $3^\circ$),
and compare $R_\theta(I_{b_0}, z_{a_0\to a_1})$ with $I_{b_1}$.
For \emph{inverse}, we compare $R_\theta(I_a, z_{a\to b}+z_{b\to a})$ with $I_a$.
For \emph{cycle}, we compare $R_\theta\big(I_a, (z_{a\to b}\oplus z_{b\to c})\oplus z_{c\to a}\big)$ with $I_a$,
where $z\oplus z' = z+z'+s f_\phi([z;z'])$ denotes the learned composition in Eq.~(3).
As baselines, we use the zero latent (no motion) and a latent from a random other scene.

\noindent\textbf{Results.}
Although none of the three properties is used as a training objective, all of them emerge in the learned latent (\Cref{tab:geo_consistency}).
\emph{Cross-scene transfer:} a latent borrowed from another scene clearly outperforms the zero and random latents and approaches the target's own latent.
Latents of the same motion are also aligned across scenes, whereas latents of different motions from the same scene are not.
The latent thus encodes motion largely independently of scene content.
We attribute this to the reconstruction setup: the renderer already receives the scene appearance from $I_a$, so $z_{a\to b}$ only needs to carry the motion.
\emph{Inverse consistency:} this is the strongest of the three.
$z_{b\to a}$ is almost exactly $-z_{a\to b}$ (cosine $0.995$), so moving forward and back recovers $I_a$ nearly as well as direct reconstruction.
This suggests that the latent space behaves approximately like a vector space of motions.
\emph{Cycle consistency:} closed loops render closer to the start view than open chains or loops closed by a random latent.
The effect is weaker than inverse consistency because $\oplus$ was never trained on chains that mix forward and backward motions; adding inverse or cycle losses, or training $\oplus$ on such chains, would likely strengthen it.

\begin{table}[h]
\centering
\caption{\textbf{Geometric consistency on held-out scenes.}}
\label{tab:geo_consistency}
\setlength{\tabcolsep}{5pt}
\resizebox{0.7\linewidth}{!}{%
\begin{tabular}{llcc}
\toprule
 & & RECON & ScanNet \\
Test & Latent applied & PSNR$\uparrow$ & PSNR$\uparrow$ \\
\midrule
\multirow{4}{*}{Cross-scene transfer}
 & own $z_{b_0\to b_1}$ (reference)              & 20.7 & 18.1 \\
 & \textbf{transferred} $z_{a_0\to a_1}$         & \textbf{18.6} & \textbf{17.5} \\
 & random other scene                            & 14.0 & 13.2 \\
 & zero (no motion)                              & 14.4 & 13.4 \\
\midrule
\multirow{2}{*}{Inverse}
 & \textbf{forward + backward} $z_{a\to b}{+}z_{b\to a}$ & \textbf{27.9} & \textbf{32.1} \\
 & forward only $z_{a\to b}$                     & 14.8 & 14.2 \\
\midrule
\multirow{3}{*}{Cycle}
 & \textbf{closed loop} $a{\to}b{\to}c{\to}a$    & \textbf{18.5} & \textbf{16.7} \\
 & open chain $a{\to}b{\to}c$                    & 16.1 & 15.3 \\
 & loop closed by a random motion                & 14.5 & 14.0 \\
\bottomrule
\end{tabular}}
\end{table}

\subsection{Robustness to Large Transitions and Viewpoint Changes}
\label{app:large_transition}

Our pre-training objectives operate on short local segments.
We therefore test whether accuracy degrades when the start and goal views differ substantially.

\noindent\textbf{Setup.}
We re-use the test splits of \textbf{all four benchmarks} and group the existing samples by difficulty.
For each start-goal pair we compute three difficulty measures from the ground-truth poses:
(i) the heading difference between the start and goal frames, which measures how much the viewpoint changes;
(ii) the straight-line displacement between start and goal; and
(iii) the average speed, i.e., the path length divided by the duration.
We then run the same checkpoint as in the main experiments on every pair, without any re-training or fine-tuning, sort the pairs into bins along each measure, and report the mean ATE.

\begin{figure}[h]
  \centering
  \includegraphics[width=1.0\linewidth]{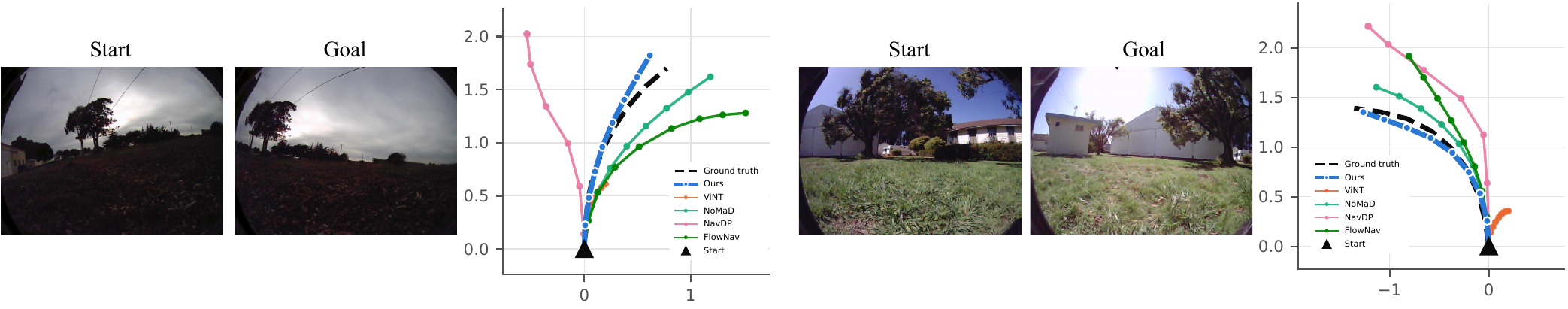}
  \caption{\textbf{Predictions under large viewpoint changes.} Selected RECON examples. The predicted trajectories recover the correct turning direction and curvature.}
  \label{fig:large_viewpoint}
\end{figure}

\noindent\textbf{Results.}
As shown in \Cref{tab:large_viewpoint}, the error remains nearly constant up to a $60^\circ$ heading change and grows substantially only beyond $90^\circ$.
Displacement and speed show the same trend: accuracy is stable across moderate bins and degrades mainly in the most extreme one.
Compared with E-RayZer, the strongest baseline, NavCompose achieves a lower ATE in every bin of all three measures.
\Cref{fig:large_viewpoint} further shows that, even under large rotations, the predictions recover the correct turning direction and curvature, compared with ViNT, NoMaD, NavDP, and FlowNav.
These results suggest that the learned latent remains reliable over a wide range of motions.
We hypothesize that the remaining failures are mainly caused by limited view overlap between the start and goal views.

\begin{table}[h]
  \centering
  \caption{\textbf{Average ATE over all test samples of the four datasets}, grouped by each of the three difficulty measures.}
  \label{tab:large_viewpoint}
  \resizebox{\linewidth}{!}{%
  \begin{tabular}{lcc c lcc c lcc}
    \toprule
    \multicolumn{3}{c}{Heading difference $|\Delta\psi|$} & &
    \multicolumn{3}{c}{Start--goal displacement} & &
    \multicolumn{3}{c}{Average speed} \\
    \cmidrule{1-3} \cmidrule{5-7} \cmidrule{9-11}
     & E-RayZer & Ours & & & E-RayZer & Ours & & & E-RayZer & Ours \\
    \midrule
    $0$--$30^\circ$  & 0.344 & \textbf{0.316} & & $<1$\,m     & 0.361 & \textbf{0.336} & & $<0.6$\,m/s       & 0.334 & \textbf{0.326} \\
    $30$--$60^\circ$ & 0.333 & \textbf{0.315} & & $1$--$2$\,m & 0.330 & \textbf{0.319} & & $0.6$--$1.0$\,m/s & 0.309 & \textbf{0.291} \\
    $60$--$90^\circ$ & 0.408 & \textbf{0.394} & & $2$--$4$\,m & 0.403 & \textbf{0.384} & & $1.0$--$1.5$\,m/s & 0.401 & \textbf{0.387} \\
    $\geq 90^\circ$  & 0.729 & \textbf{0.639} & & $\geq 4$\,m & 0.858 & \textbf{0.802} & & $\geq 1.5$\,m/s   & 0.686 & \textbf{0.617} \\
    \bottomrule
  \end{tabular}}
\end{table}

\subsection{Qualitative Results}

The examples further show that the learned transition space produces smooth and coherent visual changes under interpolation and extrapolation. This suggests that the representation captures continuous viewpoint dynamics beyond its use for navigation.

\begin{figure*}[h]
\centering
\includegraphics[width=\textwidth]{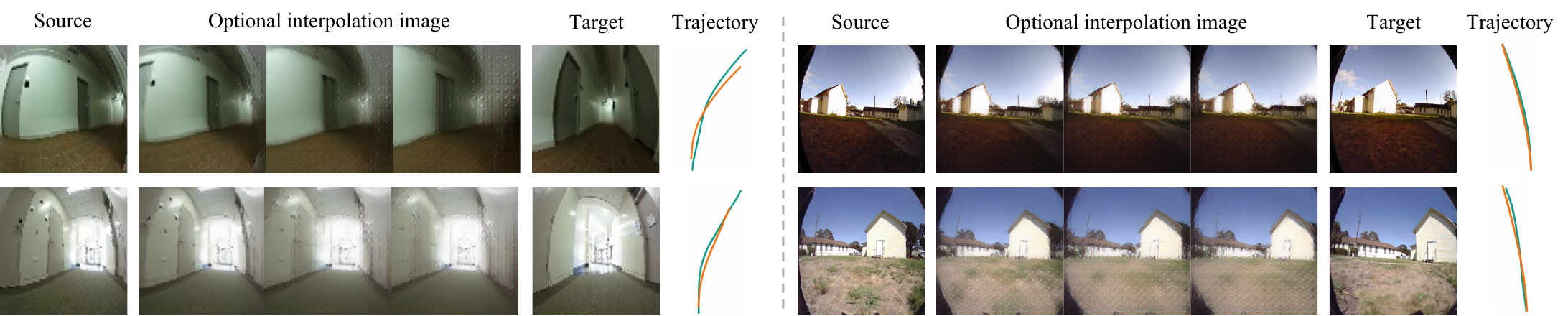}
\caption{
Additional qualitative results of trajectory prediction and latent interpolation. We show more examples of intermediate views rendered from interpolated transition latents, together with the corresponding \textcolor{gtcolor}{ground-truth (GT)} and \textcolor{predcolor}{predicted (Pred)} trajectories. The results further illustrate the smoothness of the learned transition space and its effectiveness for waypoint prediction.
}
\label{fig:traj_supp}
\end{figure*}

\begin{figure*}[h]
\centering
\includegraphics[width=\textwidth]{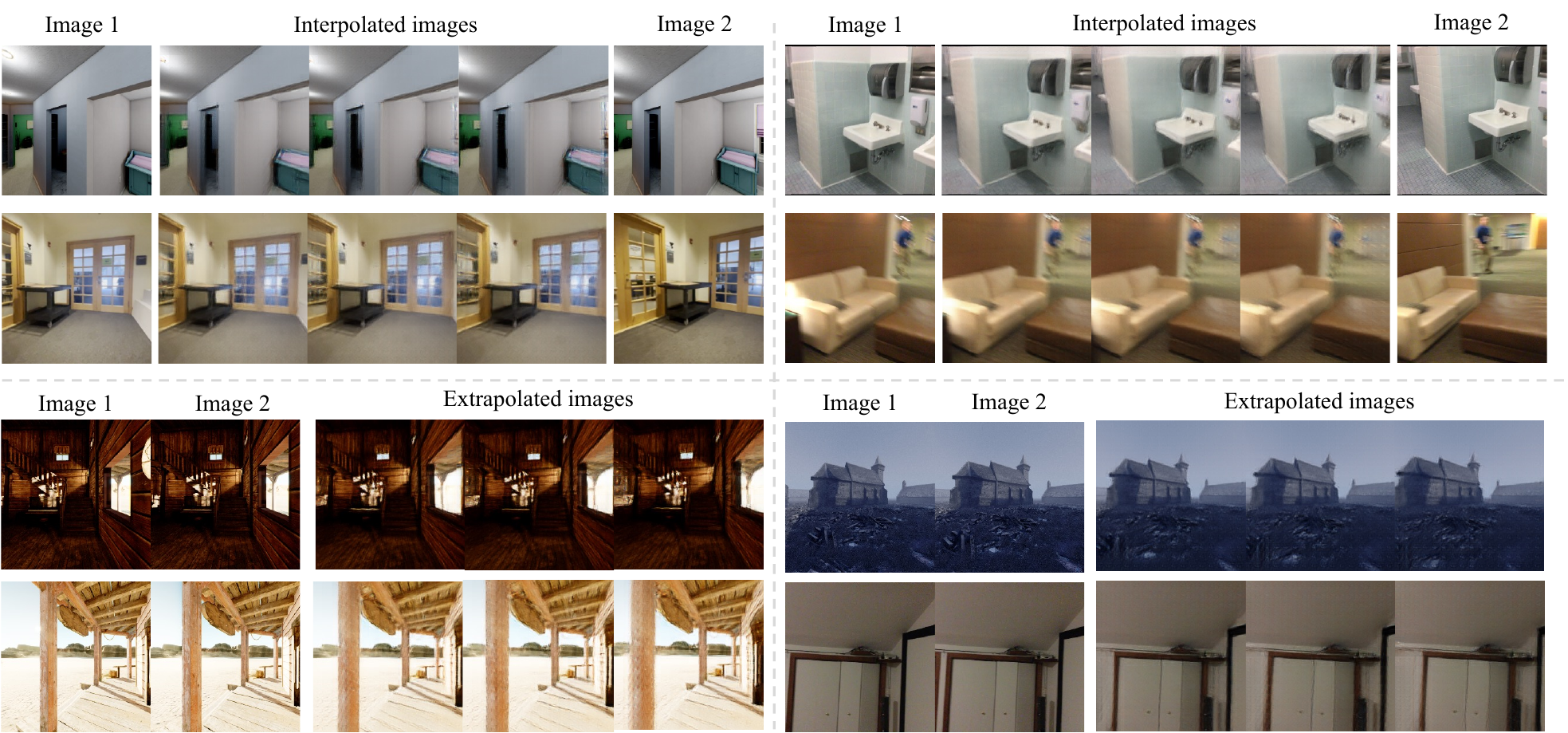}
\caption{
Additional qualitative results of latent interpolation and extrapolation.
The learned transition space supports smooth interpolation between observed viewpoints and plausible short-horizon extrapolation beyond them.
}
\label{fig:inter_supp}
\end{figure*}

\subsection{Real-World Deployment Details}
\label{app:real_world_details}

\noindent\textbf{Hardware and system setup.}
We conduct the real-world experiments using a SCOUT MINI mobile robot equipped with a rigidly mounted, forward-facing Intel RealSense D435i camera.
Only RGB observations are provided to the navigation policies, and depth measurements are not used.
The RGB stream is captured at a resolution of $640\times480$ at 30\,Hz.
Navigation decisions are updated at 4\,Hz, while velocity commands are published at 20\,Hz.
Model inference and robot control are executed locally on a computer equipped with an Intel Core i7-11800H CPU and an NVIDIA GeForce RTX 3080 Laptop GPU, running Ubuntu 22.04 and ROS2 Humble.
The maximum linear and angular velocities are limited to 0.20\,m/s and 0.40\,rad/s, respectively.
The deployment does not use external positioning or a separate obstacle-avoidance module outside the learned navigation policies.
Wheel odometry is used only for chassis monitoring, safety checks, and logging; it is not provided to the policies or used for topological localization.

\noindent\textbf{Topological navigation protocol.}
For each route, we teleoperate the robot once while recording the forward-facing RGB stream.
After removing stationary segments at the beginning and end of the recording, images are sampled at approximately one-second intervals to construct a unidirectional topological map.
The same route-specific map, node-selection procedure, goal-switching rule, and low-level controller are used for ViNT, NoMaD, and \method.

At each navigation step, the system evaluates candidate nodes within
$[\hat{n}_t-4,\hat{n}_t+5]$, clipped to the map boundaries, where $\hat{n}_t$ is the current topological-node estimate.
The navigation model predicts a distance and a sequence of local waypoints for each candidate.
The predicted distance is a learned temporal/frame-distance category rather than a metric distance in meters.
ViNT and NoMaD produce this distance directly, whereas the normalized distance output of \method\ is rescaled by the deployment adapter using its training normalization factor of 20.
A shared switching threshold of 3.0 is applied to the resulting category-valued distance predictions.

The candidate with the minimum predicted distance identifies the nearest topological node.
When the minimum distance falls below the switching threshold, the current-node estimate and local goal are advanced to the subsequent node.
The third waypoint associated with the selected goal is converted into linear and angular velocity commands by the shared controller.
Once the estimated closest node reaches the final topological node, the shared navigation layer declares completion and immediately publishes zero-velocity commands.

Method-specific adapters retain the native preprocessing of each model while exposing the same distance-and-waypoint interface to the downstream navigation stack.
ViNT and NoMaD use their native temporal observation contexts together with the candidate goal image, whereas \method\ uses only the latest RGB observation and the candidate goal image.
No model parameters are updated using observations from the evaluation routes.

\noindent\textbf{Evaluation protocol.}
Each method is evaluated 10 times on each of the 6 routes.
Before every trial, the robot is placed in the same start region with approximately the same heading.
The physical goal region corresponds to the location at which the final topological image was recorded.
A trial is considered successful if the robot reaches the physical goal region and the rollout ends with the robot stationary within that region, without collision or corrective human intervention.
Merely passing through the goal region without completing the rollout there is not counted as success.

The internal \texttt{goal\_reached} signal is retained for logging but is not required for determining the physical outcome.
Switching to remote-control mode solely to terminate a rollout after confirmed arrival within the goal region is not considered corrective intervention.
Any operator takeover used to redirect or correct the robot before successful arrival is counted as a failure.
Trials that do not reach and finish within the goal region before the 15-minute safety limit are also counted as failures.

\begin{figure*}[h]
\centering
\includegraphics[width=\textwidth]{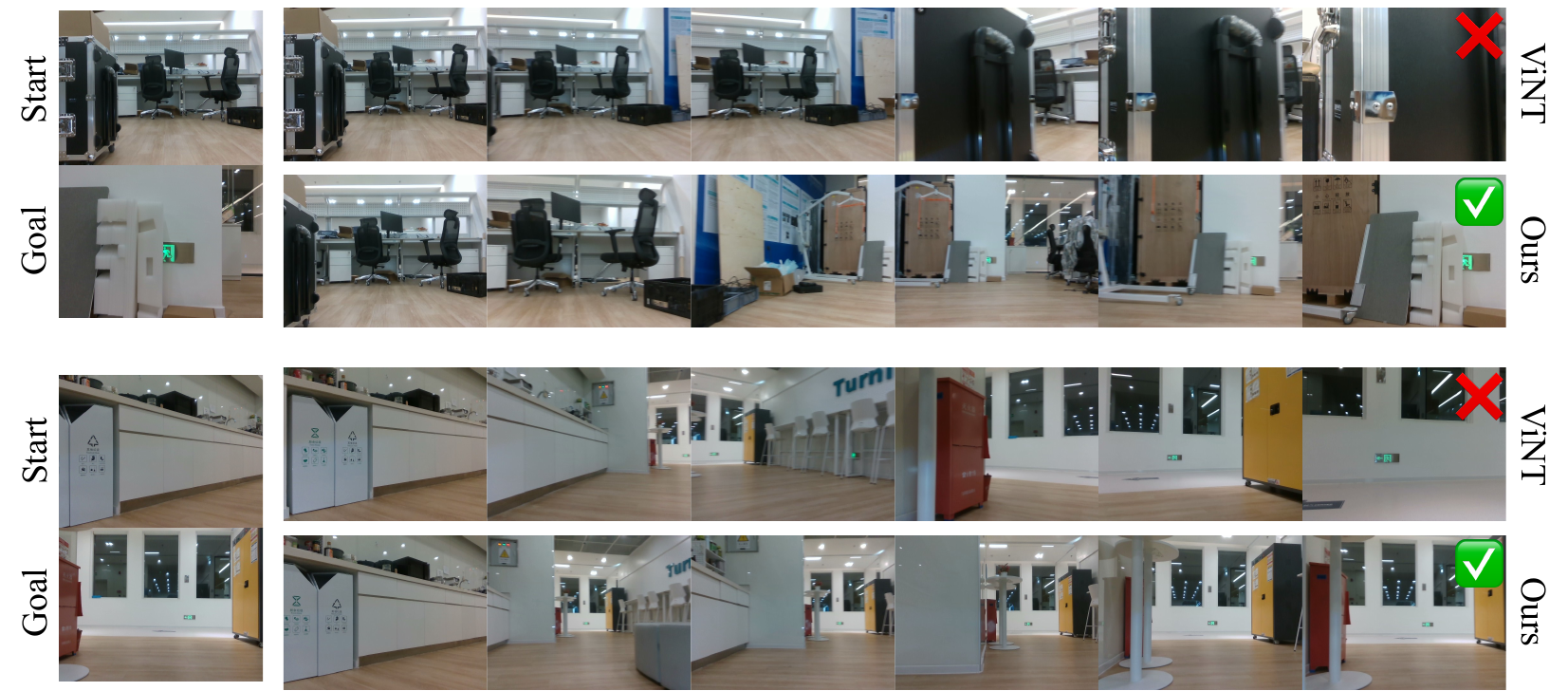}
\vspace{-3mm}
\caption{
\textbf{Real-world image-goal navigation results.}
Two representative cases are shown, with ViNT and \method~evaluated from the same start and goal observations. In the first case, ViNT deviates from the correct route and collides with an obstacle, while in the second case it reaches the goal vicinity but fails to stop. In contrast, \method~successfully reaches and stops within the target region in both cases.
}
\label{fig:real_world_additional}
\end{figure*}

\noindent\textbf{Qualitative real-world results.}
\Cref{fig:real_world_additional} shows two representative real-world rollouts of ViNT and \method. In the first case, ViNT deviates from the correct route and eventually collides with an obstacle before reaching the goal. In the second case, ViNT approaches the target region but fails to stop and continues moving beyond it, violating the stopped-in-goal success criterion. In contrast, \method~successfully reaches the target and stops within the physical goal region in both cases. These examples highlight the improved robustness of \method~for real-world image-goal navigation, including both obstacle-aware navigation and accurate goal stopping.

\subsection{Robustness to Environmental Perturbations}

\begin{figure}[h]
    \centering
    \includegraphics[width=\linewidth]{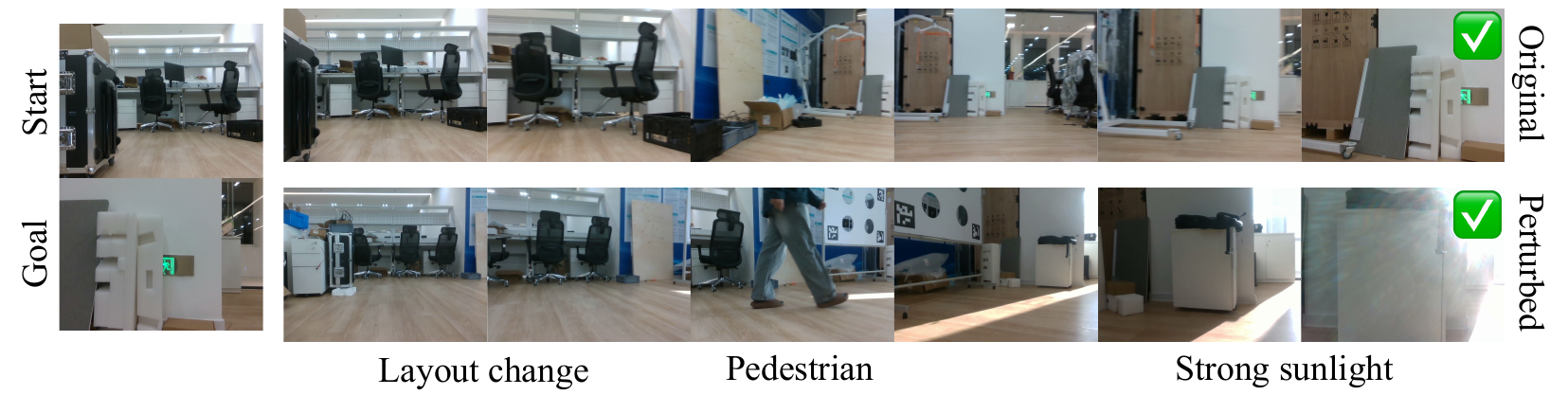}
    \caption{\textbf{Real-world navigation under environmental perturbations.} Top: a rollout under the original conditions in which the topological map was recorded. Bottom: a rollout on the same route and map with minor layout changes, a pedestrian crossing the camera view, and strong direct sunlight. \method~reaches and stops within the goal region in both cases.}
    \label{fig:real_world_perturbation}
\end{figure}

To evaluate how sensitive \method~is to changes in environmental conditions, we repeat the Office route under three types of perturbation that are not present when the topological map is recorded (\Cref{fig:real_world_perturbation}): (1) \emph{minor layout changes}, where objects along the route are moved or added; (2) \emph{dynamic obstacles}, where a pedestrian walks through the camera view; and (3) \emph{extreme lighting}, where strong direct sunlight causes overexposure and hard shadows on the floor. The topological map, goal images and all model parameters are kept unchanged, so the observations during execution can differ substantially in appearance from the stored subgoal images. In this rollout, \method~still reaches and stops within the goal region. These results suggest that the learned transition representation captures viewpoint changes between observations rather than relying on exact appearance matching, which allows it to tolerate scene changes and extreme illumination shifts between mapping and execution.

\section{More experimental details}

\subsection{Representation Baselines}
\label{app:baselines}

Unsupervised Foundation Models baselines share the same readout, trajectory head, and training recipe, so they differ only in the frozen backbone. Each backbone encodes the current and goal images independently. We read four intermediate layers evenly spaced in depth, and fuse them by a learned weighted sum after layer normalization. The fused patch tokens of both images, together with 2D positional and view embeddings, serve as the memory of a lightweight Transformer decoder. Then learnable queries gather features from these patch tokens via cross-attention, and MLP heads then map the decoded queries to the waypoints and the distance to the goal. Only this head is trained.
\Cref{tab:backbone_readout} lists the layers read from each backbone. RAE and RAEv2 reuse frozen DINOv2 encoders, so we read their pixel decoders, the only component unique to RAE.

\begin{table}[h]
  \centering
  \small
  \setlength{\tabcolsep}{4pt}
  \caption{Readout layers of each backbone. $D$ is the token dimension.}
  \label{tab:backbone_readout}
  \begin{tabular}{@{}lllr@{}}
    \toprule
    Backbone & Architecture & Readout layers & $D$ \\
    \midrule
    DINOv2 & ViT-B/14 (with registers) & 3, 6, 9, 12 & 768 \\
    DINOv3 & ViT-B/16 & 3, 6, 9, 12 & 768 \\
    JEPA & I-JEPA ViT-H/14 & 8, 16, 24, 32 & 1280 \\
    V-JEPA2 & ViT-L/16 & 6, 12, 18, 24 & 1024 \\
    VAE & SD-VAE conv.\ enc. & down2, down3.res0, down3, mid & 2048 \\
    RAE & ViT-S/14 enc.\ + ViT-XL dec. & dec.\ 7, 14, 21, 28 & 1152 \\
    RAEv2 & ViT-B/14 enc.\ + ViT-XL dec. & dec.\ 7, 14, 21, 28 & 1152 \\
    \bottomrule
  \end{tabular}
\end{table}

\subsection{Architecture of the encoder and renderer}

\begin{figure*}[h]
  \centering
  \includegraphics[width=1.0\linewidth]{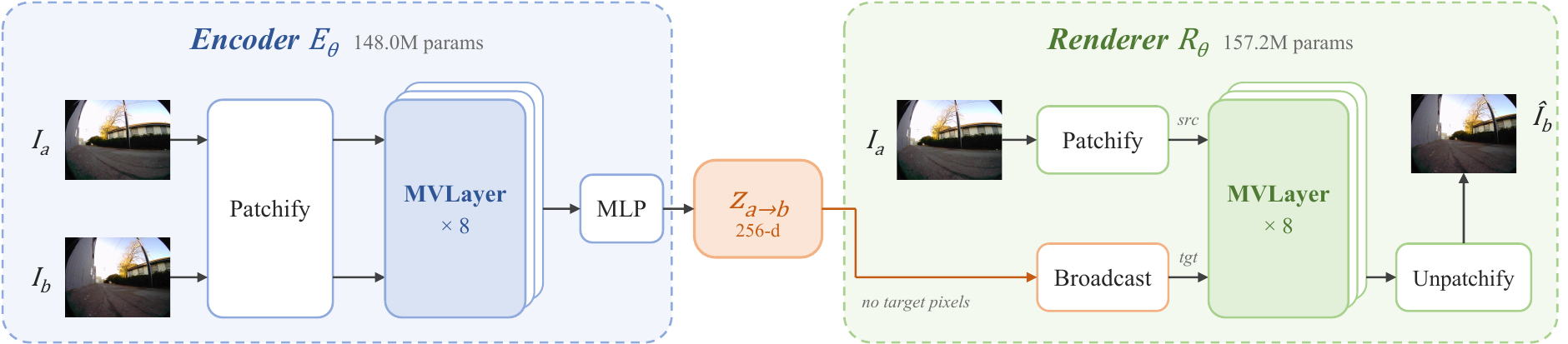}
  \caption{\textbf{Architecture of the transition encoder and renderer.}
The encoder $E_\theta$ jointly processes $I_a$ and $I_b$ and maps them to a 256-dimensional transition latent $z_{a\to b}$.
The renderer $R_\theta$ reconstructs $\hat I_b$ from $I_a$ and $z_{a\to b}$, without access to any target pixels.}
  \label{fig:encoder_renderer}
\end{figure*}

As shown in~\Cref{fig:encoder_renderer}, the encoder $E_\theta$ and the renderer $R_\theta$ are both multi-view Transformers consisting of 8 MVLayer blocks (width 1024, 16 heads), operating on $256\times256$ images with $16\times16$ patches. Each MVLayer combines global attention across all views with self-attention within each view. The encoder patchifies $I_a$ and $I_b$, appends learnable global tokens, processes both views jointly, and maps the resulting global tokens to a 256-dimensional transition latent $z_{a\to b}$ with a small MLP head.
The renderer patchifies the source image $I_a$, and forms the target tokens by broadcasting $z_{a\to b}$ to every patch position, without any target pixels. After 8 MVLayers, the target tokens are unpatchified into $\hat{I}_b$, so all information about the target view must pass through $z_{a\to b}$.
The architecture follows XFactor.
Both networks are randomly initialized and trained from scratch, without any pretrained weights. The encoder and renderer have 148.0M and 157.2M parameters, respectively; the renderer is discarded after pre-training.

\subsection{Training Data}

\noindent\textbf{Stage 1: self-supervised pre-training.}
Pre-training uses only RGB frames, without any action or pose labels.
The non-navigation video pool contains 11,907 videos (6.13M frames) from five sources:
DL3DV (10,488 videos / 3.60M frames), ScanNet (1,364 / 2.18M), LAVN (9 / 6K), TartanGround (36 / 50K), and CityWalker (10 / 298K).
This pool is used together with the RGB frames of the trajectory data, without any action, pose, or waypoint labels, giving 27,178 videos (7.05M frames) in total.

\noindent\textbf{Stage 2: trajectory head.}
The trajectory head is trained on the training splits of four navigation datasets,
totaling 15,271 trajectories (0.92M frames) and 106,688 samples:
RECON (55,952), SACSoN (22,919), Go Stanford (18,352), and SCAND (9,465).
Overall, the unlabeled pool is about $7.7\times$ larger than the labeled navigation data (7.05M vs.\ 0.92M frames).

\section{Limitations}
While our approach learns structured visual transition representations that transfer effectively to image-goal navigation, several limitations remain. First, the learned latent primarily captures local, short-horizon viewpoint transitions and does not explicitly model long-term planning or global scene structure. Second, its ability to interpolate and extrapolate depends on the coverage and diversity of the pre-training trajectories, and may degrade for large viewpoint changes or observations far outside the training distribution. Finally, our current downstream evaluation focuses on waypoint prediction; integrating the learned representation with longer-horizon planning remains an important direction for future work.

\end{document}